\pdfoutput=1
\documentclass[letterpaper]{article}
\usepackage{aaai2027}
\usepackage[hyphens]{url}
\usepackage{graphicx}
\usepackage{natbib}
\usepackage{caption}
\usepackage{amsmath}
\usepackage{amssymb}
\usepackage{algorithm}
\usepackage{algorithmic}

\usepackage{newfloat}
\usepackage{listings}
\DeclareCaptionStyle{ruled}{labelfont=normalfont,labelsep=colon,strut=off}
\floatstyle{ruled}
\newfloat{listing}{tb}{lst}{}
\floatname{listing}{Listing}

\usepackage{booktabs}
\usepackage{multirow}
\usepackage{array}
\usepackage{tabularx}
\usepackage{colortbl}
\makeatletter\providecommand*\insert@pcolumn{\insert@column}\makeatother
\definecolor{oursrow}{RGB}{226,239,218}

\newcommand{\textlink}[2]{\leavevmode
	\pdfstartlink attr{/Border [0 0 0]} user{/Subtype /Link /A << /S /URI /URI (#1) >>}%
	#2\pdfendlink}

\definecolor{citecolor}{RGB}{0,90,180}
\makeatletter
\def\hyper@natanchorstart#1{%
	\raisebox{\baselineskip}[0pt][0pt]{\pdfdest name{cite.#1} xyz\relax}}
\def\hyper@natanchorend{}
\def\hyper@natlinkstart#1{\leavevmode
	\pdfstartlink attr{/Border [0 0 0]} goto name{cite.#1}\begingroup\color{citecolor}}
\def\hyper@natlinkend{\endgroup\pdfendlink}
\def\hyper@natlinkbreak#1#2{#1}
\makeatother

\newcommand{\papertitle}{KineBridge-WAM: Bridging 3D Scene Geometry with Robot Actions via Kinematic 3D Velocity for Occlusion-Robust World Action Models}
\title{\papertitle}
\copyrighttext{\raggedright\hspace*{1.8em}Emails: \textlink{mailto:chupeng.liu@sydney.edu.au}{chupeng.liu@sydney.edu.au}, \textlink{mailto:tom.cai@sydney.edu.au}{tom.cai@sydney.edu.au}}
\author{
    \mdseries
    Chupeng Liu\textsuperscript{\rm 1,\rm 2}\equalcontrib,
    Jialin Liu\textsuperscript{\rm 2}\equalcontrib,
    Zijun Qiu\textsuperscript{\rm 2,\rm 3},
    Yinchen Tian\textsuperscript{\rm 2,\rm 4},
    Yantong Hao\textsuperscript{\rm 2,\rm 5},\\
    Runkai Zhao\textsuperscript{\rm 1},
    Weijian Xie\textsuperscript{\rm 2},
    Donghui Shen\textsuperscript{\rm 2},
    Zhichao Ye\textsuperscript{\rm 2},
    Nan Wang\textsuperscript{\rm 2},\\
    Weidong Cai\textsuperscript{\rm 1}\corresponding,
    Guofeng Zhang\textsuperscript{\rm 2,\rm 6}\corresponding,
    Haomin Liu\textsuperscript{\rm 2}
}
\affiliations{
    \vspace{4pt}%
    \textsuperscript{\rm 1}The University of Sydney\qquad
    \textsuperscript{\rm 2}InSpatio\qquad
    \textsuperscript{\rm 3}Shanghai Jiao Tong University\\
    \textsuperscript{\rm 4}Huazhong University of Science and Technology\qquad
    \textsuperscript{\rm 5}East China Normal University\\
    \textsuperscript{\rm 6}State Key Lab of CAD\&CG, Zhejiang University
}

\usepackage{etoolbox}
\makeatletter
\patchcmd{\@maketitle}{Corresponding author\ifaaai@corrmulti{s}\fi.}{Corresponding authors.}{}{\PackageError{main}{footnote patch failed}{}}
\makeatother

\begin{document}

\maketitle

\begin{abstract}
For manipulation, World Action Models (WAMs) reuse video diffusion priors to predict scene evolution together with executable robot actions. Recent geometry-aware WAMs incorporate 3D cues to enrich scene representations, yet inferring appropriate robot actions from incomplete scene geometry remains challenging under occlusion. Forward kinematics grounds actions in a shared 3D space with depth observations, offering a physically grounded basis for bridging scene geometry with robot actions. Building on this insight, we introduce KineBridge-WAM, a WAM trained in two stages that connects the visual--depth and action branches of a Mixture-of-Transformers (MoT) through a learnable scene--action bridge grounded in kinematics-derived 3D velocities. We introduce a visual--depth branch that fuses video tokens with Spatial Grounding Tokens (SGTs), combining inherited video priors with independent depth supervision to learn geometry-aware representations. Within the MoT, Kinematic Bridge Queries (KBQs) aggregate scene and action information through block-sparse attention, forming a learnable interface between the visual--depth and action streams. In Stage~2, the Kinematic 3D Velocity Field (K3DV) provides auxiliary supervision for KBQs through the frame-to-frame motion of fixed gripper-surface points computed via forward kinematics along recorded trajectories, tying geometric understanding to action generation. Experiments show that KineBridge-WAM sets a new state of the art on LIBERO-Occ both with and without wrist-camera observations, reaches 92.73\% average success on RoboTwin~2.0, and supports real-world deployment with efficient action-only inference. Code is available at \textlink{https://github.com/ViTracing/research-kinebridge-wam}{\url{https://github.com/ViTracing/research-kinebridge-wam}}.

\end{abstract}

\section{Introduction}
Vision-Language-Action (VLA) models~\cite{wang2026vla,li2026ditea,zhong2026dexgraspvla,song2026reconvla,wang2026latentvla,zhang2026grounding,pertsch2025fast,zhao2025cot,zhen20243dvla} output actions directly from images and language. World Action Models (WAMs)~\cite{lai2025world,zhu2025unified,lyu2025dywa,ye2026world,wu2026oscar} instead start from large-scale video diffusion priors and learn how the world will evolve together with the actions a robot can execute. However, the spatial priors available from RGB observations alone are often insufficient to support robot manipulation.

\begin{figure}[!t]
    \centering
    \includegraphics[width=\columnwidth]{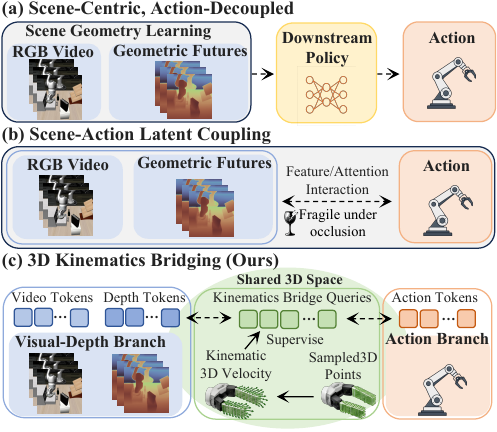}
    \caption{Geometry--action paradigms for WAMs. (a) Action-decoupled approaches learn scene evolution before action modeling. (b) Latent coupling jointly models scenes and actions via feature or attention interactions. (c) Kinematics grounds actions in a 3D space shared with scene geometry.}
    \label{fig:kinebridge-teaser}
    \vspace{-10pt}
\end{figure}

Recent work has therefore introduced 3D representations to augment scene-centric prediction beyond 2D appearance. As shown in Fig.~\ref{fig:kinebridge-teaser}, several approaches adopt action-decoupled formulations that treat 3D as a scene-side prediction target and recover actions downstream~\cite{tesseract2025,gem4d2026,rynnworld4d2026,mvista4d2026}. These approaches enrich scene prediction with geometric structure but rely on downstream modules to map predicted geometry to executable actions. Inferring appropriate actions remains challenging when scene geometry is incomplete, particularly under occlusion.

Beyond decoupled prediction, recent WAMs couple geometry and action through latent representations via feature or attention interactions~\cite{wam4d2026,xwam2026,mecowam2026,wsa12026,starry2026}. However, latent coupling alone may not ensure that geometric scene evolution effectively guides action generation, particularly when occlusion limits geometric evidence. It may also underutilize the 3D spatial information inherent in robot actions. This motivates the question: \textit{How can scene geometry and robot actions be bridged through a common geometric space to support reliable action generation under occlusion?}

Forward kinematics provides a physically grounded way to expose the spatial structure encoded by robot actions. By mapping joint configurations and gripper states to the 3D motion of points attached to the robot, it converts action trajectories into kinematically consistent geometric signals. Recent world models demonstrate the value of such kinematic 3D representations~\cite{kinema4d2026,eawm2026,pointworld2026}, but treat robot actions as given conditions for world prediction rather than as guidance for action generation. This motivates leveraging kinematics-derived 3D motion to couple scene geometry with action prediction under incomplete visual observations.

Building on this insight, we introduce KineBridge-WAM, a two-stage WAM that connects the visual--depth and action branches of a Mixture-of-Transformers (MoT) through \textbf{Kinematic Bridge Queries (KBQs)} supervised by a \textbf{Kinematic 3D Velocity Field (K3DV)}. In Stage~1, RGB observations and aligned depth maps are encoded as video tokens and \textbf{Spatial Grounding Tokens (SGTs)}, respectively. Shared initialization and spatially aligned fusion promote compatibility between appearance and geometry, while independent depth supervision preserves depth-specific geometric information. KBQs are inserted between the visual--depth and action sequences and aggregate first-frame RGB and depth features with action features through block-sparse attention, providing a learnable bridge between scene geometry and action prediction. In Stage~2, we compute K3DV by propagating fixed gripper-surface points through forward kinematics along recorded robot trajectories and expressing their frame-to-frame displacements in the end-effector frame. This auxiliary supervision grounds KBQs in embodiment-specific 3D motion and strengthens the connection between scene geometry and action prediction. At inference, the model generates action chunks directly from the first-frame RGB-D observation without future visual rollouts. Our contributions are:
\begin{itemize}
    \item We use 3D space as a shared bridge between scene-centric geometry and robot actions, rather than as an auxiliary enhancement to 2D visual representations only.
    \item We introduce KineBridge-WAM, a two-stage WAM that integrates depth through Spatial Grounding Tokens (SGTs) and bridges visual geometry with actions using Kinematic Bridge Queries (KBQs) supervised by the Kinematic 3D Velocity Field (K3DV).
    \item We set a new state of the art on LIBERO-Occ, reach 92.73\% average success on RoboTwin~2.0, and validate rollouts on a real-world manipulation task.
\end{itemize}

\section{Related Work}
\subsection{Geometry-Aware World Action Models}

A World Action Model (WAM) predicts upcoming scenes together with executable actions~\cite{luo2026being,maes2026leworldmodel,agarwal2026cosmos,guo2026ctrlworld,zhang2026worldinworld,daniel2026latent,wan2026worldagen,he2026pre,lancaster2024modem}. Recent 3D approaches follow two directions. One predicts geometry before action recovery: TesserAct~\cite{tesseract2025} and GEM-4D~\cite{gem4d2026} recover actions from geometry-aware rollouts through separate inverse-dynamics or geometric action-synthesis pipelines; RynnWorld-4D predicts RGB, depth, and optical flow and feeds these predictive features to a downstream policy~\cite{rynnworld4d2026}; MVISTA-4D performs test-time trajectory inference against generated multi-view RGB-D futures before residual action decoding~\cite{mvista4d2026}; and RoboFlow4D predicts language-conditioned 3D flows as motion plans~\cite{roboflow4d2026}. The other jointly models geometry and action: WAM4D regularizes shared features by distilling depth into action-visible features~\cite{wam4d2026}, and X-WAM jointly denoises RGB-D futures and action chunks~\cite{xwam2026}. Others strengthen this coupling through action-aware feature interactions or attention mechanisms: MECo-WAM uses action-weighted 4D supervision~\cite{mecowam2026}, WSA$_1$ reciprocally predicts 3D worlds and actions~\cite{wsa12026}, and STARRY uses 3D proximity to bias actions~\cite{starry2026}. However, the former rely on downstream modules to recover actions, the latter couple geometry and actions only in latent space, and none provides a shared metric basis linking the two.

\begin{figure*}[!t]
    \centering
    \includegraphics[width=\textwidth]{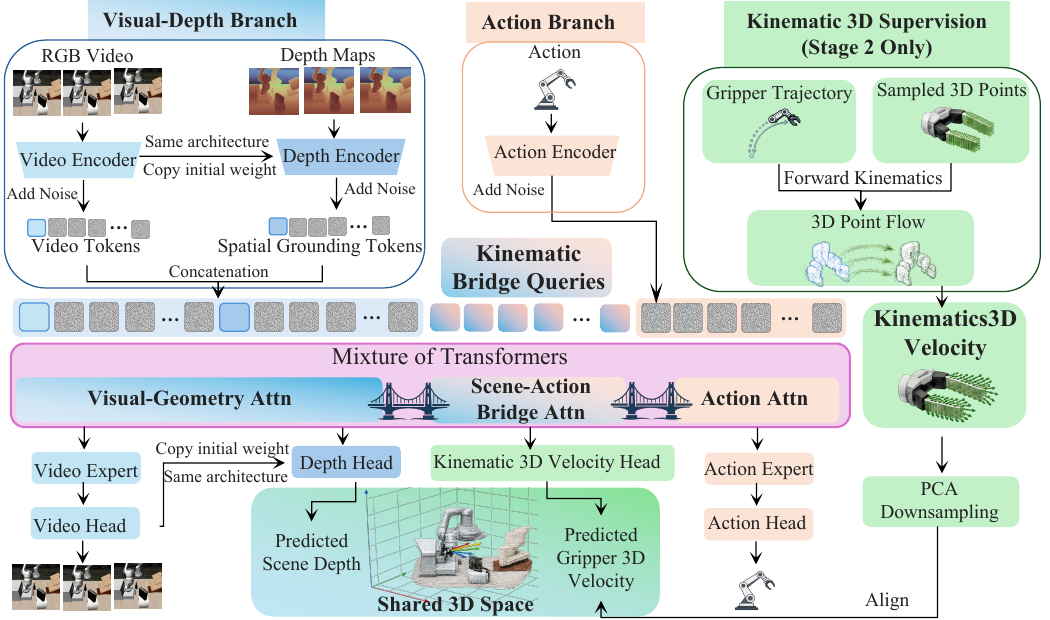}
    \caption{Overview of KineBridge-WAM. In the MoT backbone, Kinematic Bridge Queries (KBQs) connect the action branch with the visual--depth branch, which combines video tokens and Spatial Grounding Tokens (SGTs). In Stage~2, KBQs are supervised by the Kinematic 3D Velocity Field (K3DV) derived from actions via forward kinematics.}
    \label{fig:framework}
    \vspace{-5pt}
\end{figure*}

\subsection{Action 3D Grounding}
Explicit 3D representations can ground perception--action decisions and robot motion. PerAct selects 6-DoF voxel actions~\cite{shridhar2022peract}, RVT predicts gripper poses from multi-view 3D observations~\cite{goyal2023rvt}, 3D Diffusion Policy uses sparse point clouds for continuous actions~\cite{ze2024dp3}, and SpatialVLA uses ego-centric 3D position encodings and adaptive action grids~\cite{qu2025spatialvla}. GeoPredict further leverages predictive kinematics and 3D Gaussian geometry for precise VLA manipulation~\cite{qian2026geopredict}. FlowBot3D predicts object-articulation flows for planning~\cite{eisner2022flowbot3d}. In generative settings, Kinema4D~\cite{kinema4d2026} and EA-WM~\cite{eawm2026} use kinematically valid robot motion to construct trajectory conditions and kinematic-to-visual fields for future-world prediction, and PointWorld represents robot trajectories and scene evolution as metric 3D point flows~\cite{pointworld2026}. These world models treat robot actions as given conditions rather than as guidance for action generation, while 3DFlowAction optimizes actions from object flows predicted by a 3D flow world model~\cite{zhi2025flowaction}. These methods select spatial actions or use scene- and object-centric motion for prediction or planning. In contrast, our bridge is directly supervised by embodiment-specific metric motion trajectories that vary over time and are derived directly from robot actions.

\section{Methodology}
\subsection{Preliminaries}
\label{sec:method_prelim}

\paragraph{Problem formulation.}
Given a current observation $x_0=(V_0,D_0)$ comprising the first frame of an RGB video $V_0$ and its registered depth map $D_0$, as well as a language instruction $\ell$ and an optional proprioceptive state $p_0$, the policy predicts a future action chunk according to:
\begin{equation}
    A_{1:T}=\pi_\theta(x_0,\ell,p_0).
    \label{eq:problem_formulation}
\end{equation}
The model can optionally also generate the future RGB and depth videos $(V_{1:T},D_{1:T})$ in a joint generation mode; we use the action-only mode for efficient deployment. During training, we noise the future RGB and depth sequences and the action chunk at diffusion timestep $\tau$ while keeping the first-frame observation $x_0$ clean. With tildes denoting noisy inputs, the model produces stage-specific outputs:
\begin{equation}
\begin{aligned}
&\pi_\theta(x_0,\widetilde V_{\tau,1:T},\widetilde D_{\tau,1:T},\widetilde A_{\tau,1:T},\ell,p_0)\\
&\quad=
\begin{cases}
    (\widehat U^a,\widehat U^v,\widehat U^d), & \text{Stage~1},\\
    (\widehat U^a,\widehat U^v,\widehat U^d,\widehat Y^{\mathrm{kin}}), & \text{Stage~2},
\end{cases}
\end{aligned}
\label{eq:stage_outputs}
\end{equation}
where Stage~1 jointly learns the flow-matching predictions $\widehat U^a$, $\widehat U^v$, and $\widehat U^d$ for actions, RGB, and depth, respectively, to model the scene's spatiotemporal geometric evolution. Stage~2 additionally predicts $\widehat Y^{\mathrm{kin}}$, a compact encoding of the Kinematic 3D Velocity Field of sampled gripper-surface points, to ground the action representation in metric 3D space.

\paragraph{Backbone.}
KineBridge-WAM extends FastWAM~\cite{FastWAM}, which couples video and action experts through masked attention in a Mixture-of-Transformers (MoT). The Video Expert models scene evolution, while the Action Expert conditions on clean first-frame visual tokens to predict actions without future video rollouts. We further introduce Spatial Grounding Tokens (Sec.~\ref{sec:sgt}) to encode scene geometry and Kinematic Bridge Queries supervised by the Kinematic 3D Velocity Field (Sec.~\ref{sec:kinematic_bridge}) to bridge the visual--depth and action streams in shared 3D space, preserving efficient action-only inference.

\subsection{Spatial Grounding Tokens}
\label{sec:sgt}
The visual--depth branch augments the pretrained video branch with a depth-processing counterpart that shares its architecture and initial weights. It encodes RGB observations and resolution-aligned depth maps into video tokens and Spatial Grounding Tokens (SGTs), respectively. These token streams are concatenated before the MoT, while the SGTs retain an independent prediction target.

For each depth map $D_t\in\mathbb{R}^{H\times W\times 1}$, we scale it by $\kappa_d$, clip it to $[0,1]$, replicate its channel three times, and linearly map the result to $[-1,1]$, yielding $\bar D_t\in\mathbb{R}^{H\times W\times 3}$. The depth encoder $E_d$ is initialized with the architecture and weights of the video encoder $E_v$ and is then frozen. The clean RGB and depth latents are:
\begin{equation}
    Z^v=E_v(V_{0:T}),
    \qquad
    Z^d=E_d(\bar D_{0:T}).
    \label{eq:video_depth_latents}
\end{equation}
RGB and depth latents are corrupted using the same diffusion timestep $\tau$. After noising, the latent slices corresponding to the first frame are replaced by their clean values, yielding conditioned latents $\widetilde Z^v_\tau$ and $\widetilde Z^d_\tau$. The depth patch embedding $P_d$ is initialized from the video patch embedding $P_v$ but remains independently trainable. Applying the two patch embeddings to these conditioned latents yields:
\begin{equation}
\resizebox{0.98\columnwidth}{!}{$\displaystyle
    S^v=P_v(\widetilde Z^v_\tau)\in\mathbb{R}^{L_v\times d},
    \qquad
    S^d=P_d(\widetilde Z^d_\tau)\in\mathbb{R}^{L_d\times d}.
$}
    \label{eq:sgt}
\end{equation}
Shared initialization places the two streams in compatible feature spaces, while the trainable depth embedding preserves modality-specific geometry. Their aligned spatial layouts and common token dimension enable direct concatenation into a unified visual--geometry sequence, which is projected into the queries, keys, and values $X\in\{Q,K,V\}$ used by the MoT:
\begin{equation}
\begin{aligned}
    S^{\mathrm{vis\text{-}geo}}&=\operatorname{concat}(S^v,S^d),\\
    X^{\mathrm{vis\text{-}geo}}&=\operatorname{proj}_x(S^{\mathrm{vis\text{-}geo}}),
    \quad x\in\{q,k,v\}.
\end{aligned}
    \label{eq:vd_qkv}
\end{equation}
Both streams use the same spatiotemporal rotary positional encoding, but depth receives a disjoint temporal offset. Corresponding RGB and depth patches therefore share spatiotemporal structure while remaining distinguishable by modality. After the MoT, the joint sequence is split back into RGB tokens $S_{\mathrm{out}}^v$ and SGTs $S_{\mathrm{out}}^d$. Their flow-matching targets are predicted as:
\begin{equation}
    \widehat U^d=H_d(S_{\mathrm{out}}^d),
    \qquad
    \widehat U^v=H_v\bigl(Exp_v(S_{\mathrm{out}}^v)\bigr),
    \label{eq:output_heads}
\end{equation}
where $Exp_v$ is the Video Expert, and $H_v$ and $H_d$ are the video and depth output heads, respectively. The depth head copies the architecture and initialization of $H_v$ but is trained independently. Given clean latents $Z$ and Gaussian noise $\epsilon$, the flow-matching targets are $U=\epsilon-Z$. The depth and video objectives are:
\begin{equation}
\resizebox{0.98\columnwidth}{!}{$\displaystyle
    \mathcal{L}_d=\mathbb{E}_{\tau,\epsilon^d}
    \left[\left\|\widehat U^d-U^d\right\|_2^2\right],
    \qquad
    \mathcal{L}_v=\mathbb{E}_{\tau,\epsilon^v}
    \left[\left\|\widehat U^v-U^v\right\|_2^2\right].
$}
\label{eq:depth_video_losses}
\end{equation}

By jointly modeling resolution-aligned RGB tokens and SGTs while predicting an independent depth target, SGTs preserve explicit scene-centric geometry throughout the MoT, providing a spatial foundation for bridging visual evolution with robot actions.

\subsection{Kinematic Scene--Action Bridging}
\label{sec:kinematic_bridge}

\paragraph{Kinematic Bridge Queries.}

Building on the explicit scene geometry encoded by SGTs, we introduce $M$ learnable Kinematic Bridge Queries (KBQs) to associate scene dynamics with embodiment-specific motion:
\begin{equation}
\begin{aligned}
    S^b&=[b_1,\ldots,b_M]\in\mathbb{R}^{M\times d},\\
    b_i&\sim\mathcal{N}(0,\sigma_b^2I),
\end{aligned}
    \label{eq:kbq_init}
\end{equation}
where each $b_i$ is initialized from a zero-mean isotropic Gaussian with variance $\sigma_b^2$ and assigned a dedicated spatial positional offset. During training, KBQs are inserted between the visual--depth and action streams and use their own query, key, and value projections, forming $[S^v;S^d;S^b;S^a]$.

\begin{figure}[!t]
    \centering
    \includegraphics[width=0.96\columnwidth]{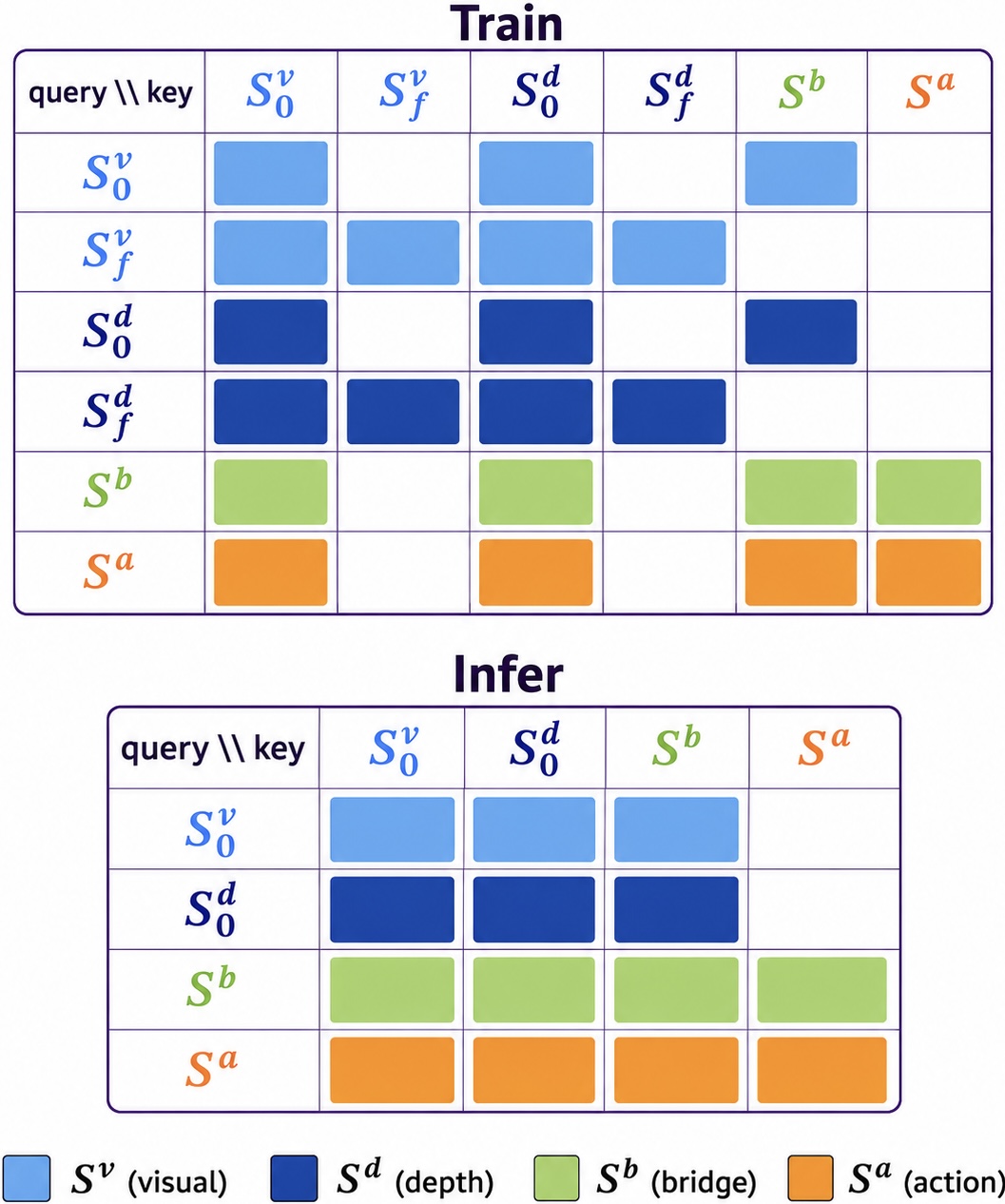}
    \caption{Block-sparse MoT attention masks during training and inference. Colored cells denote allowed query--key interactions among visual, depth, bridge, and action tokens.}
    \label{fig:attention_mask}
\vspace{-15pt}
\end{figure}

To let RGB, depth, and action tokens exchange information without exposing the policy to ground-truth future observations, we impose the block-sparse attention mask in Fig.~\ref{fig:attention_mask}. Let $S^v_0$ and $S^d_0$ denote first-frame RGB tokens and SGTs, and $S^v_f$ and $S^d_f$ their future counterparts. First-frame RGB and depth tokens attend only to first-frame visual--depth tokens and KBQs. Future RGB and depth tokens attend only to visual--depth tokens across all frames. KBQs and action tokens attend only to first-frame visual--depth, bridge, and action tokens. At inference, removing future RGB and depth tokens leaves $[S^v_0;S^d_0;S^b;S^a]$ with unchanged connections among the retained tokens.
KBQs thus connect scene geometry and robot actions within the model, aggregating their shared spatial-dynamics information.

\begin{table*}[!t]
\centering
\large
\caption{LIBERO-Occ success rates (\%), evaluated with or without wrist-camera observations. VIM denotes the viewpoint-imagination policy introduced with LIBERO-Occ~\cite{li2026libero}. Bold marks the best result and underline the second best.}
\label{tab:libero_occ_results}
\setlength{\tabcolsep}{1pt}
\begin{tabular}{@{}l|>{\centering\arraybackslash}p{0.075\textwidth}|c|*{5}{>{\centering\arraybackslash}p{0.108\textwidth}}@{}}
\toprule
Method & Year & Wrist image & Spatial & Goal & Object & \mbox{LIBERO-10} & Avg. \\
\midrule
\midrule
$\pi_{0.5}$   & 2025 & \multirow{9}{*}{w/o wrist} & 39.00 & 40.20 & 64.00 & 19.00 & 40.55 \\
OpenVLA     & 2024 & & 39.20 & 37.40 & 65.60 & 20.40 & 40.65 \\
X-WAM       & 2026& & 39.40 & 51.80 & 54.00 & 21.60 & 41.70 \\
OpenVLA-OFT & 2025 & & 48.00 & 44.80 & 75.60 & 23.40 & 47.95 \\
$\pi_0$       & 2024 & & 52.40 & 56.00 & 72.40 & 16.40 & 49.30 \\
UniVLA      & 2025 & & 61.00 & \underline{67.40} & 78.80 & 21.20 & 57.10 \\
FastWAM     & 2026 & & 74.40 & 58.80 & \underline{86.40} & \underline{29.20} & 62.20 \\
VIM         & 2026 & & \underline{76.40} & \textbf{74.60} & 84.20 & 25.00 & \underline{65.05} \\
\rowcolor{oursrow}
\textbf{KineBridge-WAM (ours)} & 2026& & \textbf{78.80} & 65.00 & \textbf{87.20} & \textbf{34.60} & \textbf{66.40} \\

\midrule
VIM         & 2026 & \multirow{4}{*}{w/ wrist} & 83.00 & 81.00 & 92.00 & 40.00 & 74.00 \\
X-WAM       & 2026 & & 79.60 & 84.20 & 94.40 & \underline{61.20} & 79.85 \\
FastWAM     & 2026 & & \underline{91.80} & \underline{85.60} & \underline{94.60} & 60.00 & \underline{83.00} \\
\rowcolor{oursrow}
\textbf{KineBridge-WAM (ours)} & 2026 & & \textbf{92.80} & \textbf{86.80} & \textbf{95.40} & \textbf{63.20} & \textbf{84.55} \\
\bottomrule
\end{tabular}
\vspace{-5pt}
\end{table*}

\paragraph{Kinematic 3D Velocity Field.}
In Stage~2, we introduce an auxiliary supervision signal to ground the correspondence between scene geometry and robot actions in 3D space. Inspired by PointWorld's representation of motion as 3D point flows~\cite{pointworld2026}, we construct the Kinematic 3D Velocity Field (K3DV) from gripper-surface trajectories derived through forward kinematics. For every demonstration frame $t$, we read the proprioceptive state
$p_t=(q_t,g_t)$, where $q_t$ and $g_t$ denote the robot joint positions and
gripper positions, respectively. Given the robot's Unified Robot Description
Format (URDF) model, we sample $N$ fixed points exclusively on the gripper
surface and propagate them with forward kinematics under the recorded
joint and gripper states. This produces world-frame point trajectories:
\begin{equation}
    X^{w}_{0:T-1}=\operatorname{FK}_{\mathrm{URDF}}(q_{0:T-1},g_{0:T-1})
    \in\mathbb{R}^{T\times N\times 3},
    \label{eq:world_surface_trajectory}
\end{equation}
where $X^{w}_{t,n}$ is the world-coordinate position of the $n$-th sampled
gripper-surface point at frame $t$. Each point remains attached to its sampled gripper link, preserving temporal correspondence. Forward kinematics also gives the
end-effector rotation $R^{w}_{\mathrm{ee},t}\in SO(3)$ relative to the world
frame. We express the displacement of each point between consecutive frames in the instantaneous end-effector coordinate frame for $t=0,\ldots,T-2$:
\begin{equation}
    \mathcal{V}^{\mathrm{ee}}_{t,n}
    =\left(R^{w}_{\mathrm{ee},t}\right)^{\top}
    \left(X^{w}_{t+1,n}-X^{w}_{t,n}\right)\in\mathbb{R}^{3}.
    \label{eq:ee_surface_velocity}
\end{equation}
The resulting Kinematic 3D Velocity Field
$\mathcal{V}^{\mathrm{ee}}\in\mathbb{R}^{(T-1)\times N\times 3}$ encodes the
time-varying motion of the gripper geometry in an end-effector-centric metric
frame. It represents gripper translation, rotation, and finger articulation beyond a single end-effector trajectory in 3D space and is invariant to a fixed rigid transformation of the world frame. To supervise the KBQs efficiently, we flatten the $N$ point velocities at each
timestep and project them to a $d_k$-dimensional target using a PCA transform
$P_{\mathrm{kin}}$ fitted on the training set:
\begin{equation}
    y^{\mathrm{kin}}_t=P_{\mathrm{kin}}
    \operatorname{vec}\!\left(\mathcal{V}^{\mathrm{ee}}_{t,:}\right)
    \in\mathbb{R}^{d_k},
    \quad
    Y^{\mathrm{kin}}=[y^{\mathrm{kin}}_0,\ldots,y^{\mathrm{kin}}_{T-2}].
    \label{eq:kinematic_pca_target}
\end{equation}
Let $\overline S^b$ denote the KBQ features after the MoT. A lightweight head
$H_{\mathrm{kin}}$ predicts the corresponding kinematic targets, and Stage~2
minimizes:
\begin{equation}
\resizebox{0.98\columnwidth}{!}{$\displaystyle
    \widehat Y^{\mathrm{kin}}=H_{\mathrm{kin}}(\overline S^b),
    \qquad
    \mathcal{L}_{\mathrm{kin}}=
    \operatorname{SmoothL1}\!\left(\widehat Y^{\mathrm{kin}},Y^{\mathrm{kin}}\right).
$}
    \label{eq:kinematic_loss}
\end{equation}
By supervising the KBQs with gripper motion derived from actions, this objective
grounds actions in the same metric 3D space as the scene geometry captured by
depth.

\subsection{Two-Stage Training and Inference}
\label{sec:training}

Stage~1 jointly learns scene geometry and action prediction through the RGB, depth, and action flow-matching objectives $\mathcal{L}_v$, $\mathcal{L}_d$, and $\mathcal{L}_a$. Stage~2 grounds the scene--action bridge in gripper kinematics by updating only the KBQs and kinematic head $H_{\mathrm{kin}}$, with all other parameters frozen:
\begin{equation}
    \mathcal{L}_{\mathrm{S1}}=\mathcal{L}_v+\mathcal{L}_d+\mathcal{L}_a,
    \qquad
    \mathcal{L}_{\mathrm{S2}}=\mathcal{L}_{\mathrm{kin}}.
    \label{eq:training_objectives}
\end{equation}

At inference, the mask in Fig.~\ref{fig:attention_mask} retains $[S^v_0;S^d_0;S^b;S^a]$ and excludes future RGB and depth tokens. Action tokens are initialized from pure noise and denoised conditioned on the clean first-frame RGB and depth tokens and the learned KBQs. Action prediction therefore requires only the first-frame RGB-D observation, the language instruction, and optional proprioception, with no future visual rollouts.

\section{Experiments and Results}
\begin{figure*}[!t]
\centering
\includegraphics[width=\textwidth]{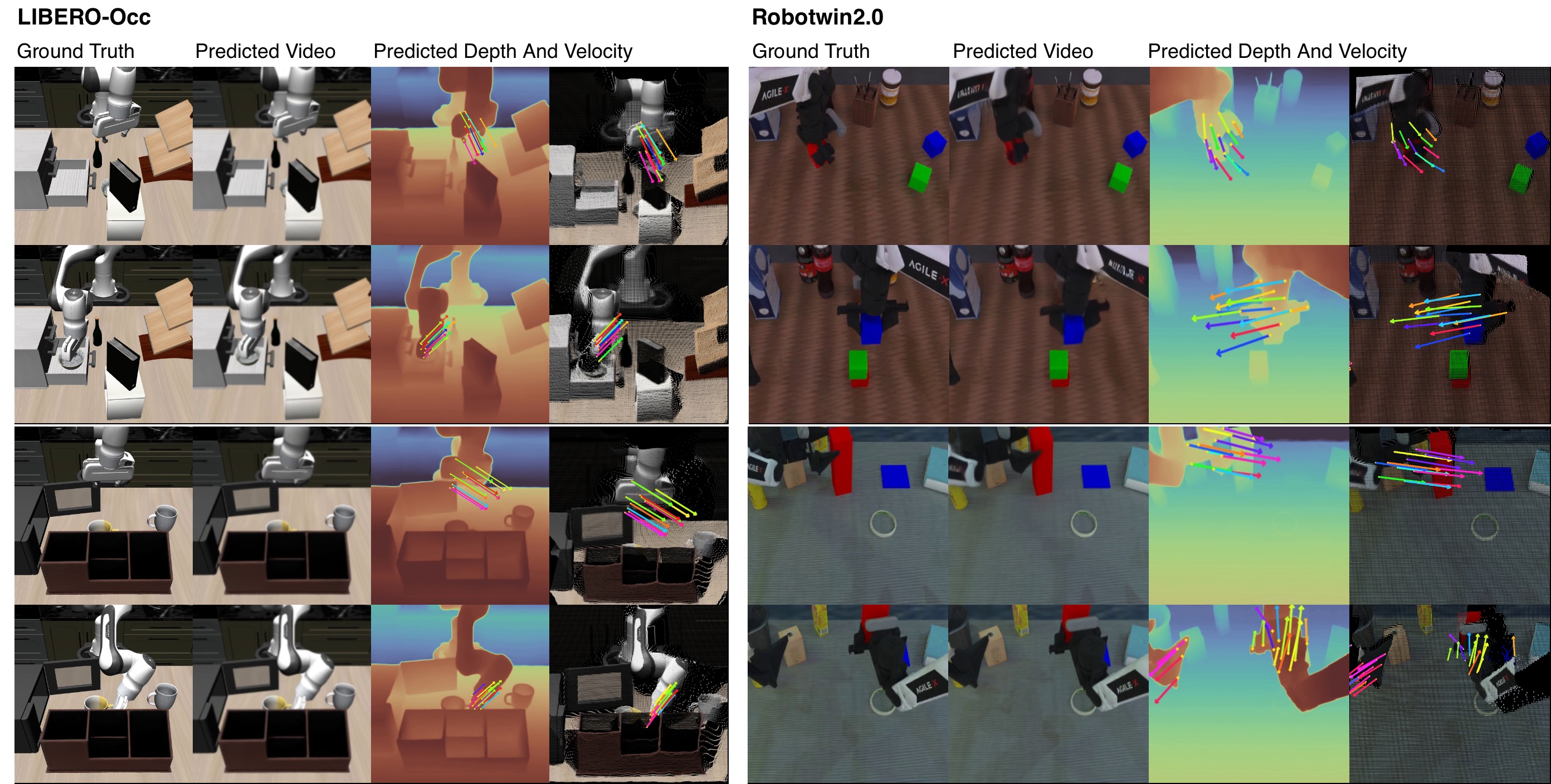}
\caption{Qualitative results on LIBERO-Occ and RoboTwin~2.0. Predicted depth and K3DV, visualized in depth and point-cloud views, ground scene geometry and gripper-surface motion in a shared 3D space.}
\label{fig:qualitative_results}
\vspace{-10pt}
\end{figure*}

\begin{table}[!t]
\centering
\large
\setlength{\tabcolsep}{2pt}
\caption{RoboTwin~2.0 success rates (\%) in the clean and randomized settings. PT denotes additional large-scale cross-domain pretraining.}
\label{tab:robotwin_results}
\begin{tabularx}{\columnwidth}{@{}l|c|>{\centering\arraybackslash}X|*{3}{>{\centering\arraybackslash}X}@{}}
\toprule
Method & PT. & Year & Clean & Rand. & Average \\
\midrule
$\pi_0$        & \checkmark          & 2024 & 65.92 & 58.40 & 62.20 \\
$\pi_{0.5}$    & \checkmark          & 2025 & 82.74 & 76.76 & 79.80 \\
Motus          & \checkmark          & 2025 & 88.66 & 87.02 & 87.80 \\
X-WAM          & \checkmark          & 2026 & 89.80 & 90.70 & 90.25 \\
LaWAM          & \checkmark          & 2026 & 92.64 & 89.80 & 91.22 \\
WAM4D          & \checkmark          & 2026 & \underline{93.80} & 89.90 & 91.80 \\
LingBot-VA     & \checkmark          & 2026 & 92.90 & 91.50 & 92.20 \\
WSA$_1$        & \checkmark          & 2026 & 93.50 & \underline{93.10} & \underline{93.30} \\
STARRY         & \checkmark          & 2026 & \textbf{93.82} & \textbf{93.30} & \textbf{93.56} \\
\midrule
FastWAM        & $\times$    & 2026 & 91.88 & 91.78 & 91.80 \\
MECo-WAM       & $\times$    & 2026 & \textbf{93.26} & \underline{91.98} & \underline{92.62} \\
\rowcolor{oursrow}
\textbf{Ours} & $\times$    & 2026 & \underline{93.18} & \textbf{92.28} & \textbf{92.73} \\
\bottomrule
\end{tabularx}
\vspace{-10pt}
\end{table}

\subsection{Experimental Setup}
We initialize KineBridge-WAM from the pretrained FastWAM checkpoint~\cite{FastWAM} and fine-tune it on LIBERO~\cite{liu2023libero} and RoboTwin~2.0~\cite{chen2026robotwin} without additional large-scale embodiment-specific pretraining data. LIBERO contains 1,712 episodes, while RoboTwin~2.0 provides 27,225 training and 275 evaluation episodes. Without additional adaptation, we then perform policy rollouts on LIBERO-Occ~\cite{li2026libero} and RoboTwin~2.0 following their respective evaluation protocols. LIBERO-Occ introduces controlled visual occlusions while preserving LIBERO's tasks and action space and provides both multiview and agent-view-only settings. We roll out under both settings and conduct all ablation studies under the agent-view-only setting, which prevents wrist-camera observations from bypassing occlusions and ensures evaluation with genuinely incomplete visual evidence. We report mean task success over 50 rollouts per task on LIBERO-Occ and 100 rollouts per task on RoboTwin~2.0, using identical evaluation budgets across methods within each benchmark.

\subsection{Implementations}
During rollouts, we obtain depth observations directly from the environment. We precompute language embeddings using the Wan2.1 text encoder. We initialize the model from the pretrained FastWAM checkpoint~\cite{FastWAM}, follow its training and rollout configurations on both benchmarks, and set the number of KBQs to 128. On LIBERO, training runs for 10 epochs on 8 A800 GPUs; the batch size is 16, the learning rate $1\times10^{-5}$, and the weight decay $10^{-2}$. On RoboTwin~2.0, training runs for 50,000 steps on 64 A800 GPUs at the same batch size, with the learning rate decayed from $1\times10^{-4}$ by a cosine schedule. In Stage~1, the trainable modules comprise the depth patch embedding; the joint visual--depth and action QKV projections; the depth head; the KBQs; and the FFN, self-attention output projection, and modulation layers of the Action Expert. All remaining parameters are frozen. In Stage~2, only the KBQs and the kinematic head are optimized.

\begin{table*}[!t]
\centering
\normalsize
\caption{Component ablation on LIBERO-Occ, demonstrating complementary gains from SGT-based geometry, KBQ-mediated cross-stream interaction, and K3DV-based kinematic scene--action grounding.}
\label{tab:ablation_components}
\setlength{\tabcolsep}{8pt}
\begin{tabular}{@{}ccc|ccccc@{}}
\toprule
SGTs & KBQs & K3DV & Spatial & Goal & Object & LIBERO-10 & Avg. \\
\midrule
      &      &      & 74.40 & 58.80 & 86.40 & 29.20 & 62.20 \\
\checkmark &      &      & 77.00 & 62.20 & 86.40 & 30.40 & 64.00 \\
\checkmark & \checkmark &      & 75.80 & 61.20 & \textbf{87.40} & 33.60 & 64.50 \\
\checkmark & \checkmark & \checkmark & \textbf{78.80} & \textbf{65.00} & 87.20 & \textbf{34.60} & \textbf{66.40} \\
\bottomrule
\end{tabular}
\vspace{-5pt}
\end{table*}

\subsection{Quantitative Results}
Tables~\ref{tab:libero_occ_results} and~\ref{tab:robotwin_results} evaluate KineBridge-WAM under occlusion and visual variation. On LIBERO-Occ, KineBridge-WAM achieves state-of-the-art success rates of 66.40\% without wrist images and 84.55\% with wrist images, improving over FastWAM~\cite{FastWAM} by 4.20 points in the agent-view-only setting. Compared with X-WAM~\cite{xwam2026}, which couples scene geometry and robot action through latent interaction, our method achieves favorable results, suggesting that shared 3D scene--action bridging can be beneficial under incomplete observations. On RoboTwin~2.0, KineBridge-WAM exceeds FastWAM (91.80\%) and MECo-WAM (92.62\%) by 0.93 and 0.11 points, respectively. The gain over MECo-WAM arises under randomized conditions. In contrast to MECo-WAM~\cite{mecowam2026}, which leverages VGGT~\cite{wang2025vggt} distillation, we attain these results without distilling a 4D reconstruction model. WSA$_1$~\cite{wsa12026} and STARRY~\cite{starry2026} report higher averages. However, both methods use broader pretraining: WSA$_1$-L uses additional simulation, egocentric human, and real-robot data, while STARRY uses egocentric video before RoboTwin fine-tuning.

\subsection{Qualitative Results}
Figure~\ref{fig:qualitative_results} visualizes predicted video scene geometry and gripper velocities of gripper-surface points in depth-map and point-cloud views on LIBERO-Occ and RoboTwin~2.0. Across both benchmarks, the predicted depth preserves scene structure while the gripper velocities demonstrate future motion tendencies. These results indicate that the model learns to bridge scene geometry and embodiment-specific motion in a shared 3D space. Additional results from real-world experiments are provided in the appendix.

\subsection{Ablation Studies}
\paragraph{Component Contributions.}\noindent
As shown in Table~\ref{tab:ablation_components}, each component yields complementary gains under agent-view-only occlusion. SGTs improve the average success rate from 62.20\% to 64.00\%, showing that resolution-aligned depth tokens preserve useful geometry under incomplete RGB evidence. KBQs further raise it to 64.50\% by facilitating visual--depth--action interaction. K3DV reaches 66.40\% by grounding gripper-surface motion through forward kinematics in the scene's metric 3D space. The full model improves the baseline by 4.20 points on average and 5.40 points on LIBERO-10.

\paragraph{Effect of Depth Integration Strategy.}\noindent
As shown in Table~\ref{tab:depth_integration_strategy}, basic depth integration provides only marginal improvements under occlusion. Direct addition increases the average success rate from 62.20\% to 62.25\%, while simple concatenation reaches only 62.50\%. These results suggest that merely injecting depth features cannot effectively reconcile visual appearance with metric geometry. In contrast, SGTs achieve the strongest overall performance. Constructed through a modality-specific depth embedding, SGTs are jointly modeled with spatially aligned RGB tokens while retaining independent depth supervision, thereby preserving explicit scene geometry and providing a reliable foundation for scene--action bridging.

\begin{table}[t]
\centering
\normalsize
\setlength{\tabcolsep}{1pt}
\caption{Depth-specialized SGTs preserve explicit scene-centric geometry, outperforming basic feature addition and concatenation on LIBERO-Occ.}
\label{tab:depth_integration_strategy}
\begin{tabular*}{\columnwidth}{@{\extracolsep{\fill}}l|ccccc@{}}
\toprule
\shortstack[l]{Depth Integration\\Strategy} & Spatial & Goal & Object & \shortstack{LIBERO-\\10} & Avg. \\
\midrule
none                           & 74.40 & 58.80 & 86.40 & 29.20 & 62.20 \\
add                            & 75.60& 59.20& 85.60& 28.60 & 62.25 \\
concat                         & 75.20& 59.40& 85.60 & 29.80 & 62.50 \\
SGTs                    & \textbf{77.00} & \textbf{62.20} & \textbf{86.40} & \textbf{30.40} & \textbf{64.00} \\
\bottomrule
\end{tabular*}
\vspace{-5pt}
\end{table}

\paragraph{Effect of Kinematic Supervision.}\noindent
Table~\ref{tab:k3dv_effectiveness} shows that optical-flow supervision yields only a marginal gain over unsupervised KBQs (64.80\% vs. 64.50\%). Inspired by GeoPredict~\cite{qian2026geopredict}, we further decode 3D Gaussians from KBQs and supervise them through rendered depth, achieving 63.40\%. K3DV instead reaches 66.40\% by supervising metric 3D gripper displacements derived from forward kinematics. These results suggest that grounding KBQs in action-relevant 3D motion provides a stronger scene--action bridge than supervising 2D scene motion or future scene geometry.

\begin{table}[t]
\centering
\normalsize
\setlength{\tabcolsep}{1pt}
\caption{K3DV supervision explicitly grounds KBQs in embodiment-specific 3D motion, outperforming no supervision, 2D optical flow, and GeoPredict on LIBERO-Occ.}
\label{tab:k3dv_effectiveness}
\begin{tabular*}{\columnwidth}{@{\extracolsep{\fill}}l|ccccc@{}}
\toprule
\shortstack[l]{Kinematic \\ Supervision} & Spatial & Goal & Object & \shortstack{LIBERO-\\10} & Avg. \\
\midrule
none          & 75.80 & 61.20 & \textbf{87.40} & 33.60 & 64.50 \\
Optical flow  & 76.40 & 61.20 & \textbf{87.40} & 34.20 & 64.80 \\
GeoPredict & 73.20 & 62.00 & 86.00 & 32.40 & 63.40 \\
\textbf{K3DV} & \textbf{78.80} & \textbf{65.00} & 87.20 & \textbf{34.60} & \textbf{66.40} \\
\bottomrule
\end{tabular*}
\vspace{-5pt}
\end{table}

\section{Conclusion}
We presented KineBridge-WAM, which treats 3D space as a shared bridge between scene-centric geometry and embodiment-specific actions rather than as an auxiliary enhancement to 2D visual representations. Spatial Grounding Tokens provide an explicit visual--depth representation, while Kinematic Bridge Queries, supervised by the Kinematic 3D Velocity Field derived through forward kinematics, connect the scene-geometry and action streams. This design makes the scene--action correspondence explicit instead of relying solely on latent co-occurrence, while preserving efficient action-only inference. KineBridge-WAM achieves state-of-the-art success rates on LIBERO-Occ, 66.40\% without and 84.55\% with wrist images, and a 92.73\% average success rate on RoboTwin~2.0. Qualitative results show that the learned bridge aligns predicted scene geometry with gripper-surface motion, and real-world experiments support its practical applicability. We will next pretrain KineBridge-WAM on larger, more varied data for stronger generalization over scenes, tasks, and robot embodiments. We will also use 3D geometric relations and kinematics to tackle the gap between simulation and real deployment, since both change little across the two domains while visual appearance and simulated physics differ substantially.

\bibliography{aaai2027}

\begin{thebibliography}{49}
\providecommand{\natexlab}[1]{#1}

\bibitem[{Agarwal et~al.(2026)Agarwal, Ali, Allen, Antolini, Aubame, Azzolini,
  Bai, Bala, Balaji, Bapst et~al.}]{agarwal2026cosmos}
Agarwal, N.; Ali, A.; Allen, J.; Antolini, M.; Aubame, A.; Azzolini, A.; Bai,
  J.; Bala, M.; Balaji, Y.; Bapst, J.; et~al. 2026.
\newblock Cosmos 3: Omnimodal World Models for Physical AI.
\newblock \emph{arXiv preprint arXiv:2606.02800}, 2026.

\bibitem[{Chen et~al.(2026)Chen, Chen, Chen, Cai, Liu, Li, Liang, Lin, Ge, Gu,
  Deng, Guo, Nian, Xie, Chen, Su, Xu, Liu, Hu, Gao, Wang, Liang, Qin, Yang,
  Luo, and Mu}]{chen2026robotwin}
Chen, T.; Chen, Z.; Chen, B.; Cai, Z.; Liu, Y.; Li, Z.; Liang, Q.; Lin, X.; Ge,
  Y.; Gu, Z.; Deng, W.; Guo, Y.; Nian, T.; Xie, X.; Chen, Q.; Su, K.; Xu, T.;
  Liu, G.; Hu, M.; Gao, H.-a.; Wang, K.; Liang, Z.; Qin, Y.; Yang, X.; Luo, P.;
  and Mu, Y. 2026.
\newblock RoboTwin 2.0: A Scalable Data Generator and Benchmark with Strong
  Domain Randomization for Robust Bimanual Robotic Manipulation.
\newblock \emph{International Conference on Machine
  Learning}, 2026.

\bibitem[{Daniel et~al.(2026)Daniel, Qi, Haramati, Zadeh, Li, Tamar, Pathak,
  and Held}]{daniel2026latent}
Daniel, T.; Qi, C.; Haramati, D.; Zadeh, A.; Li, C.; Tamar, A.; Pathak, D.; and
  Held, D. 2026.
\newblock Latent Particle World Models: Self-Supervised Object-Centric
  Stochastic Dynamics Modeling.
\newblock \emph{International Conference on Learning
  Representations}, 2026.

\bibitem[{Eisner, Zhang, and Held(2022)}]{eisner2022flowbot3d}
Eisner, B.; Zhang, H.; and Held, D. 2022.
\newblock {FlowBot3D}: Learning 3D Articulation Flow to Manipulate Articulated
  Objects.
\newblock \emph{Robotics: Science and Systems}, 2022.

\bibitem[{Goyal et~al.(2023)Goyal, Xu, Guo, Blukis, Chao, and
  Fox}]{goyal2023rvt}
Goyal, A.; Xu, J.; Guo, Y.; Blukis, V.; Chao, Y.-W.; and Fox, D. 2023.
\newblock {RVT}: Robotic View Transformer for 3D Object Manipulation.
\newblock \emph{Conference on Robot Learning}, 2023.

\bibitem[{Guo et~al.(2026{\natexlab{a}})Guo, Li, Li, Chen, Sun, Su, Wang,
  Zhang, Li, and Liu}]{xwam2026}
Guo, J.; Li, Q.; Li, P.; Chen, Z.; Sun, N.; Su, Y.; Wang, H.; Zhang, Y.; Li,
  X.; and Liu, H. 2026{\natexlab{a}}.
\newblock Unified 4D World Action Modeling from Video Priors with Asynchronous
  Denoising.
\newblock \emph{arXiv preprint arXiv:2604.26694}, 2026.

\bibitem[{Guo et~al.(2026{\natexlab{b}})Guo, Shi, Chen, and
  Finn}]{guo2026ctrlworld}
Guo, Y.; Shi, L.~X.; Chen, J.; and Finn, C. 2026{\natexlab{b}}.
\newblock Ctrl-World: A Controllable Generative World Model for Robot
  Manipulation.
\newblock \emph{2nd Workshop on World Models: Understanding, Modelling
  and Scaling at the International Conference on Learning Representations}, 2026.

\bibitem[{He et~al.(2026)He, Zhang, Lin, Xu, and Pan}]{he2026pre}
He, H.; Zhang, Y.; Lin, L.; Xu, Z.; and Pan, L. 2026.
\newblock Pre-Trained Video Generative Models as World Simulators.
\newblock \emph{AAAI Conference on Artificial
  Intelligence}, volume~40, 4645--4653, 2026.

\bibitem[{Huang et~al.(2026)Huang, Chao, Mousavian, Liu, Fox, Mo, and
  Fei-Fei}]{pointworld2026}
Huang, W.; Chao, Y.-W.; Mousavian, A.; Liu, M.-Y.; Fox, D.; Mo, K.; and
  Fei-Fei, L. 2026.
\newblock {PointWorld}: Scaling 3D World Models for In-The-Wild Robotic
  Manipulation.
\newblock \emph{arXiv preprint arXiv:2601.03782}, 2026.

\bibitem[{Jiang et~al.(2026)Jiang, Zhang, Yin, Chen, Wang, Yu, Zeng, Cao, Wang,
  Song, and Shen}]{wsa12026}
Jiang, J.; Zhang, J.; Yin, Z.; Chen, R.; Wang, S.; Yu, Z.; Zeng, P.; Cao, X.;
  Wang, X.; Song, J.; and Shen, H.~T. 2026.
\newblock {$\mathrm{WSA}_1$}: A 3D-Centric World-Spatial-Action Model for
  Generalizable Robot Control.
\newblock \emph{arXiv preprint arXiv:2607.03941}, 2026.

\bibitem[{Lai et~al.(2025)Lai, Cao, Xu, Wu, Lin, Kong, Yu, and
  Zhang}]{lai2025world}
Lai, H.; Cao, J.; Xu, J.; Wu, H.; Lin, Y.; Kong, T.; Yu, Y.; and Zhang, W.
  2025.
\newblock World Model-Based Perception for Visual Legged Locomotion.
\newblock \emph{IEEE International Conference on Robotics and
  Automation}, 11531--11537, 2025.

\bibitem[{Lancaster et~al.(2024)Lancaster, Hansen, Rajeswaran, and
  Kumar}]{lancaster2024modem}
Lancaster, P.; Hansen, N.; Rajeswaran, A.; and Kumar, V. 2024.
\newblock {MoDem-V2}: Visuo-Motor World Models for Real-World Robot
  Manipulation.
\newblock \emph{IEEE International Conference on Robotics and
  Automation}, 7530--7537, 2024.

\bibitem[{Li and Wang(2026)}]{li2026ditea}
Li, C.; and Wang, X. 2026.
\newblock DiTEA: Mixture-of-Experts for Vision-Language-Action Model in Robotic
  Manipulation.
\newblock \emph{AAAI Conference on Artificial
  Intelligence}, volume~40, 18379--18387, 2026.

\bibitem[{Li et~al.(2026{\natexlab{a}})Li, Zhang, Wang, Huang, and
  Wei}]{li2026libero}
Li, T.; Zhang, J.; Wang, S.; Huang, X.; and Wei, Z. 2026{\natexlab{a}}.
\newblock LIBERO-Occ: Evaluating and Improving Vision-Language-Action Models
  under Scene-Induced Occlusion via Viewpoint Imagination.
\newblock \emph{arXiv preprint arXiv:2606.10862}, 2026.

\bibitem[{Li et~al.(2026{\natexlab{b}})Li, Wei, Cao, Wang, Chi, Bai, Sun, Li,
  Zhang, Jia, Tang, Han, and Zhang}]{wam4d2026}
Li, Y.; Wei, X.; Cao, J.; Wang, H.; Chi, X.; Bai, C.; Sun, Q.; Li, J.; Zhang,
  X.; Jia, P.; Tang, J.; Han, S.; and Zhang, S. 2026{\natexlab{b}}.
\newblock {WAM4D}: Fast 4D World Action Model via Spatial Register Tokens.
\newblock \emph{arXiv preprint arXiv:2606.14048}, 2026.

\bibitem[{Lin et~al.(2026)Lin, Chen, Xu, Li, Wang, Jing, Xu, Zhao, Sheil, Chau,
  and Liu}]{roboflow4d2026}
Lin, S.; Chen, J.; Xu, H.; Li, Z.; Wang, G.; Jing, Y.; Xu, S.; Zhao, R.; Sheil,
  B.; Chau, L.-P.; and Liu, G. 2026.
\newblock {RoboFlow4D}: A Lightweight Flow World Model Toward Real-Time
  Flow-Guided Robotic Manipulation.
\newblock \emph{arXiv preprint arXiv:2605.17522}, 2026.

\bibitem[{Liu et~al.(2023)Liu, Zhu, Gao, Feng, Liu, Zhu, and
  Stone}]{liu2023libero}
Liu, B.; Zhu, Y.; Gao, C.; Feng, Y.; Liu, Q.; Zhu, Y.; and Stone, P. 2023.
\newblock {LIBERO}: Benchmarking Knowledge Transfer for Lifelong Robot Learning.
\newblock \emph{Advances in Neural Information Processing Systems},
  volume~36, 44776--44791, 2023.

\bibitem[{Luo et~al.(2026)Luo, Zhang, Feng, Zheng, Xu, Xu, Xi, Fu, and
  Lu}]{luo2026being}
Luo, H.; Zhang, W.; Feng, Y.; Zheng, S.; Xu, H.; Xu, C.; Xi, Z.; Fu, Y.; and
  Lu, Z. 2026.
\newblock {Being-H0.7}: A Latent World-Action Model from Egocentric Videos.
\newblock \emph{arXiv preprint arXiv:2605.00078}, 2026.

\bibitem[{Lyu et~al.(2025)Lyu, Li, Shi, Xu, Wang, and Wang}]{lyu2025dywa}
Lyu, J.; Li, Z.; Shi, X.; Xu, C.; Wang, Y.; and Wang, H. 2025.
\newblock {DyWA}: Dynamics-Adaptive World Action Model for Generalizable
  Non-Prehensile Manipulation.
\newblock \emph{IEEE/CVF International Conference on
  Computer Vision}, 11058--11068, 2025.

\bibitem[{Maes et~al.(2026)Maes, Lidec, Scieur, LeCun, and
  Balestriero}]{maes2026leworldmodel}
Maes, L.; Lidec, Q.~L.; Scieur, D.; LeCun, Y.; and Balestriero, R. 2026.
\newblock {LeWorldModel}: Stable End-to-End Joint-Embedding Predictive
  Architecture from Pixels.
\newblock \emph{arXiv preprint arXiv:2603.19312}, 2026.

\bibitem[{Pertsch et~al.(2025)Pertsch, Stachowicz, Ichter, Driess, Nair, Vuong,
  Mees, Finn, and Levine}]{pertsch2025fast}
Pertsch, K.; Stachowicz, K.; Ichter, B.; Driess, D.; Nair, S.; Vuong, Q.; Mees,
  O.; Finn, C.; and Levine, S. 2025.
\newblock {FAST}: Efficient Action Tokenization for Vision-Language-Action
  Models.
\newblock \emph{arXiv preprint arXiv:2501.09747}, 2025.

\bibitem[{Qian et~al.(2026)Qian, Han, Shi, Xiao, Yang, Shi, and
  Jiang}]{qian2026geopredict}
Qian, J.; Han, B.; Shi, C.; Xiao, L.; Yang, L.; Shi, S.; and Jiang, L. 2026.
\newblock {GeoPredict}: Leveraging Predictive Kinematics and 3D Gaussian
  Geometry for Precise {VLA} Manipulation.
\newblock \emph{IEEE/CVF Conference on Computer Vision and Pattern
  Recognition}, 2026.

\bibitem[{Qu et~al.(2025)Qu, Song, Chen, Yao, Ye, Ding, Wang, Gu, Zhao, Wang,
  and Li}]{qu2025spatialvla}
Qu, D.; Song, H.; Chen, Q.; Yao, Y.; Ye, X.; Ding, Y.; Wang, Z.; Gu, J.; Zhao,
  B.; Wang, D.; and Li, X. 2025.
\newblock {SpatialVLA}: Exploring Spatial Representations for
  Visual-Language-Action Model.
\newblock \emph{Robotics: Science and Systems}, 2025.

\bibitem[{Shridhar, Manuelli, and Fox(2022)}]{shridhar2022peract}
Shridhar, M.; Manuelli, L.; and Fox, D. 2022.
\newblock Perceiver-Actor: A Multi-Task Transformer for Robotic Manipulation.
\newblock \emph{Conference on Robot Learning}, 2022.

\bibitem[{Song et~al.(2026)Song, Zhou, Zhao, Chen, Ding, Yan, Huang, Tang,
  Wang, and Li}]{song2026reconvla}
Song, W.; Zhou, Z.; Zhao, H.; Chen, J.; Ding, P.; Yan, H.; Huang, Y.; Tang, F.;
  Wang, D.; and Li, H. 2026.
\newblock {ReconVLA}: Reconstructive Vision-Language-Action Model as Effective
  Robot Perceiver.
\newblock \emph{AAAI Conference on Artificial
  Intelligence}, volume~40, 18549--18557, 2026.

\bibitem[{Tian et~al.(2026)Tian, Jin, Yu, Shi, Wu, Liu, Chen, and
  Huang}]{starry2026}
Tian, Y.; Jin, Y.; Yu, B.; Shi, Y.; Wu, H.; Liu, C.~H.; Chen, K.; and Huang, C.
  2026.
\newblock {STARRY}: Spatial-Temporal Action-Centric World Modeling for Robotic
  Manipulation.
\newblock \emph{arXiv preprint arXiv:2604.26848}, 2026.

\bibitem[{Wan et~al.(2026)Wan, Wang, Si, Zhang, and Li}]{wan2026worldagen}
Wan, C.; Wang, K.; Si, Y.; Zhang, P.; and Li, M. 2026.
\newblock {WorldAgen}: Unified State-Action Prediction with Test-Time World
  Model Training.
\newblock \emph{AAAI Conference on Artificial
  Intelligence}, volume~40, 18584--18592, 2026.

\bibitem[{Wang(2026)}]{wang2026latentvla}
Wang, J. 2026.
\newblock {LatentVLA}: Taming Latent Space for Generalizable and Long-Horizon
  Bimanual Manipulation.
\newblock \emph{AAAI Conference on Artificial
  Intelligence}, volume~40, 18593--18601, 2026.

\bibitem[{Wang et~al.(2025)Wang, Chen, Karaev, Vedaldi, Rupprecht, and
  Novotny}]{wang2025vggt}
Wang, J.; Chen, M.; Karaev, N.; Vedaldi, A.; Rupprecht, C.; and Novotny, D.
  2025.
\newblock {VGGT}: Visual Geometry Grounded Transformer.
\newblock \emph{IEEE/CVF Conference on Computer Vision and Pattern
  Recognition}, 5294--5306, 2025.

\bibitem[{Wang et~al.(2026{\natexlab{a}})Wang, Chen, Zhang, Karaev,
  Sch{\"o}nberger, Labatut, Bojanowski, Novotny, Vedaldi, and
  Rupprecht}]{wang2026vggtomega}
Wang, J.; Chen, M.; Zhang, S.; Karaev, N.; Sch{\"o}nberger, J.; Labatut, P.;
  Bojanowski, P.; Novotny, D.; Vedaldi, A.; and Rupprecht, C.
  2026{\natexlab{a}}.
\newblock {VGGT-$\Omega$}.
\newblock \emph{IEEE/CVF Conference on Computer Vision and Pattern
  Recognition}, 2026.

\bibitem[{Wang et~al.(2026{\natexlab{b}})Wang, Jiang, He, Sun, Zhang, He, Cao,
  Gan, Sun, Shao, and Yue}]{mvista4d2026}
Wang, J.; Jiang, Y.; He, T.; Sun, J.; Zhang, Q.; He, J.; Cao, J.; Gan, Z.; Sun,
  M.; Shao, Q.; and Yue, X. 2026{\natexlab{b}}.
\newblock {MVISTA-4D}: View-Consistent 4D World Model with Test-Time Action
  Inference for Robotic Manipulation.
\newblock \emph{arXiv preprint arXiv:2602.09878}, 2026.

\bibitem[{Wang et~al.(2026{\natexlab{c}})Wang, Ding, Li, Cui, Ge, Tong, Song,
  Zhao, Zhao, Hou et~al.}]{wang2026vla}
Wang, Y.; Ding, P.; Li, L.; Cui, C.; Ge, Z.; Tong, X.; Song, W.; Zhao, H.;
  Zhao, W.; Hou, P.; et~al. 2026{\natexlab{c}}.
\newblock {VLA-Adapter}: An Effective Paradigm for Tiny-Scale
  Vision-Language-Action Model.
\newblock \emph{AAAI Conference on Artificial
  Intelligence}, volume~40, 18638--18646, 2026.

\bibitem[{Wu and Gao(2026)}]{wu2026oscar}
Wu, Z.; and Gao, J. 2026.
\newblock OSCAR: Omni-Embodiment Action-Conditioned World Model for Robotics.
\newblock \emph{arXiv preprint arXiv:2606.04463}, 2026.

\bibitem[{Xu et~al.(2026)Xu, Zhang, Liu, Chen, Han, and Liu}]{kinema4d2026}
Xu, M.; Zhang, T.; Liu, T.; Chen, Z.; Han, X.; and Liu, Z. 2026.
\newblock {Kinema4D}: Kinematic 4D World Modeling for Spatiotemporal Embodied
  Simulation.
\newblock \emph{arXiv preprint arXiv:2603.16669}, 2026.

\bibitem[{Yang et~al.(2026)Yang, Jin, Qi, Huang, and Chen}]{eawm2026}
Yang, Z.; Jin, Y.; Qi, L.; Huang, C.; and Chen, K. 2026.
\newblock {EA-WM}: Event-Aware Generative World Model with Structured
  Kinematic-to-Visual Action Fields.
\newblock \emph{arXiv preprint arXiv:2605.06192}, 2026.

\bibitem[{Ye et~al.(2026)Ye, Ge, Zheng, Gao, Yu, Kurian, Indupuru, Tan, Zhu,
  Xiang et~al.}]{ye2026world}
Ye, S.; Ge, Y.; Zheng, K.; Gao, S.; Yu, S.; Kurian, G.; Indupuru, S.; Tan,
  Y.~L.; Zhu, C.; Xiang, J.; et~al. 2026.
\newblock World Action Models Are Zero-Shot Policies.
\newblock \emph{arXiv preprint arXiv:2602.15922}, 2026.

\bibitem[{Yuan et~al.(2026)Yuan, Dong, Liu, and Zhao}]{FastWAM}
Yuan, T.; Dong, Z.; Liu, Y.; and Zhao, H. 2026.
\newblock Fast-WAM: Do World Action Models Need Test-Time Future Imagination?
\newblock \emph{arXiv preprint arXiv:2603.16666}, 2026.

\bibitem[{Ze et~al.(2024)Ze, Zhang, Zhang, Hu, Wang, and Xu}]{ze2024dp3}
Ze, Y.; Zhang, G.; Zhang, K.; Hu, C.; Wang, M.; and Xu, H. 2024.
\newblock 3D Diffusion Policy: Generalizable Visuomotor Policy Learning via
  Simple 3D Representations.
\newblock \emph{Robotics: Science and Systems}, 2024.

\bibitem[{Zhang et~al.(2026{\natexlab{a}})Zhang, Jiang, Dai, Lu, Uzunoglu,
  Zhang, Wei, Wang, Patel, Liang, Khashabi, Peng, Chellappa, Shu, Yuille, Du,
  and Chen}]{zhang2026worldinworld}
Zhang, J.; Jiang, M.; Dai, N.; Lu, T.; Uzunoglu, A.; Zhang, S.; Wei, Y.; Wang,
  J.; Patel, V.~M.; Liang, P.~P.; Khashabi, D.; Peng, C.; Chellappa, R.; Shu,
  T.; Yuille, A.; Du, Y.; and Chen, J. 2026{\natexlab{a}}.
\newblock World-In-World: World Models in a Closed-Loop World.
\newblock \emph{International Conference on Learning
  Representations}, 2026.

\bibitem[{Zhang et~al.(2026{\natexlab{b}})Zhang, Zhu, Su, Ma, Huang, Xu, and
  Wang}]{mecowam2026}
Zhang, J.; Zhu, J.; Su, T.; Ma, C.; Huang, Z.; Xu, Y.; and Wang, H.
  2026{\natexlab{b}}.
\newblock Learning 4D Geometric Priors for Inference-Efficient World Action
  Models.
\newblock \emph{arXiv preprint arXiv:2607.05468}, 2026.

\bibitem[{Zhang et~al.(2026{\natexlab{c}})Zhang, Duan, Hao, Qiao, Dai, and
  Hou}]{zhang2026grounding}
Zhang, T.; Duan, H.; Hao, H.; Qiao, Y.; Dai, J.; and Hou, Z.
  2026{\natexlab{c}}.
\newblock Grounding Actions in Camera Space: Observation-Centric
  Vision-Language-Action Policy.
\newblock \emph{AAAI Conference on Artificial
  Intelligence}, volume~40, 18782--18790, 2026.

\bibitem[{Zhao et~al.(2026)Zhao, Zhao, Huang, Li, Zhao, and
  Li}]{rynnworld4d2026}
Zhao, H.; Zhao, X.; Huang, S.; Li, X.; Zhao, D.; and Li, Z. 2026.
\newblock {RynnWorld-4D}: 4D Embodied World Models for Robotic Manipulation.
\newblock \emph{arXiv preprint arXiv:2607.06559}, 2026.

\bibitem[{Zhao et~al.(2025)Zhao, Lu, Kim, Fu, Zhang, Wu, Li, Ma, Han, Finn
  et~al.}]{zhao2025cot}
Zhao, Q.; Lu, Y.; Kim, M.~J.; Fu, Z.; Zhang, Z.; Wu, Y.; Li, Z.; Ma, Q.; Han,
  S.; Finn, C.; et~al. 2025.
\newblock {CoT-VLA}: Visual Chain-of-Thought Reasoning for
  Vision-Language-Action Models.
\newblock \emph{IEEE/CVF Conference on Computer Vision and Pattern
  Recognition}, 1702--1713, 2025.

\bibitem[{Zhen et~al.(2024)Zhen, Qiu, Chen, Yang, Yan, Du, Hong, and
  Gan}]{zhen20243dvla}
Zhen, H.; Qiu, X.; Chen, P.; Yang, J.; Yan, X.; Du, Y.; Hong, Y.; and Gan, C.
  2024.
\newblock {3D-VLA}: A 3D Vision-Language-Action Generative World Model.
\newblock \emph{arXiv preprint arXiv:2403.09631}, 2024.

\bibitem[{Zhen et~al.(2025)Zhen, Sun, Zhang, Li, Zhou, Du, and
  Gan}]{tesseract2025}
Zhen, H.; Sun, Q.; Zhang, H.; Li, J.; Zhou, S.; Du, Y.; and Gan, C. 2025.
\newblock {TesserAct}: Learning 4D Embodied World Models.
\newblock \emph{arXiv preprint arXiv:2504.20995}, 2025.

\bibitem[{Zhi et~al.(2025)Zhi, Chen, Zhou, Dong, Wu, Han, and
  Tan}]{zhi2025flowaction}
Zhi, H.; Chen, P.; Zhou, S.; Dong, Y.; Wu, Q.; Han, L.; and Tan, M. 2025.
\newblock {3DFlowAction}: Learning Cross-Embodiment Manipulation from 3D Flow
  World Model.
\newblock \emph{arXiv preprint arXiv:2506.06199}, 2025.

\bibitem[{Zhong et~al.(2026)Zhong, Huang, Li, Zhang, Chen, Guan, Zeng, Lui, Ye,
  Liang et~al.}]{zhong2026dexgraspvla}
Zhong, Y.; Huang, X.; Li, R.; Zhang, C.; Chen, Z.; Guan, T.; Zeng, F.; Lui,
  K.~N.; Ye, Y.; Liang, Y.; et~al. 2026.
\newblock {DexGraspVLA}: A Vision-Language-Action Framework Towards General
  Dexterous Grasping.
\newblock \emph{AAAI Conference on Artificial
  Intelligence}, volume~40, 18836--18844, 2026.

\bibitem[{Zhou et~al.(2026)Zhou, Chen, Zhan, Hua, Chen, Chang, Qu, Du, Liu,
  Liang, and Wang}]{gem4d2026}
Zhou, K.; Chen, Y.; Zhan, F.; Hua, H.; Chen, G.; Chang, X.; Qu, A.; Du, Y.;
  Liu, Z.; Liang, P.~P.; and Wang, M. 2026.
\newblock {GEM-4D}: Geometry-Enhanced Video World Models for Robot
  Manipulation.
\newblock \emph{arXiv preprint arXiv:2605.22882}, 2026.

\bibitem[{Zhu et~al.(2025)Zhu, Yu, Feng, Burchfiel, Shah, and
  Gupta}]{zhu2025unified}
Zhu, C.; Yu, R.; Feng, S.; Burchfiel, B.; Shah, P.; and Gupta, A. 2025.
\newblock Unified World Models: Coupling Video and Action Diffusion for
  Pretraining on Large Robotic Datasets.
\newblock \emph{arXiv preprint arXiv:2504.02792}, 2025.

\end{thebibliography}

\appendix
\twocolumn[
\vspace{0.625in}
\begin{center}
{\LARGE\bfseries \papertitle\par}
\vspace{0.1in}
{\Large\bfseries Supplementary Material\par}
\vspace{1em}
\end{center}
]

\section{Real-World Deployment}

\subsection{Basic Setup}
We conduct a real-robot deployment study using only the right arm of a UFactory xArm~7 equipped with a G2 parallel gripper. The left arm remains inactive throughout data collection, training, inference, and physical execution. Visual observations come from a single fixed Intel RealSense D435I camera. No wrist-mounted camera or wrist-view images are used. The camera is mounted at the front edge of the worktable, approximately centered laterally between the two arms, and faces the task area from an oblique frontal view slightly below the tabletop. This placement captures the manipulation workspace and the operating right arm, while the left arm is present only as inactive background hardware. The robot is controlled in its right-base frame, and the camera-to-base extrinsic calibration is kept fixed throughout data collection and execution.

\subsection{Data and Task}
The dataset follows the LeRobot v2.1 format and comprises synchronized RGB-D observations, robot proprioception, actions, and task metadata. Each frame contains a $512\times512$ RGB image, an aligned metric depth map, the TCP position and axis-angle orientation, seven joint angles, gripper states, and a seven-dimensional normalized delta-pose-and-gripper action. RGB-D observations and robot data are recorded at 20~Hz, and the dataset also stores a sidecar containing 500 sampled gripper-surface points and their kinematic trajectories. We collect 100 episodes for the same tabletop scene and the same manipulation task. Across episodes, the task identity is fixed: the robot must grasp a partially occluded red apple from the tabletop, move around the obstacle, and place the apple on the plate positioned on top of the black box. The variation comes from the initial object placement; for each episode, the apple is randomized to a different tabletop location within the reachable workspace. Data are collected by replay: a demonstration first records joint states, TCP poses, and gripper commands; the arm then returns to the recorded start pose and replays the arm and gripper trajectory while RGB-D observations, robot states, actions, and timestamps are recorded. The task instruction used for training and inference is \texttt{Place the red apple on the plate on the black box}. 

\begin{figure*}[!t]
    \centering
    \includegraphics[width=\textwidth]{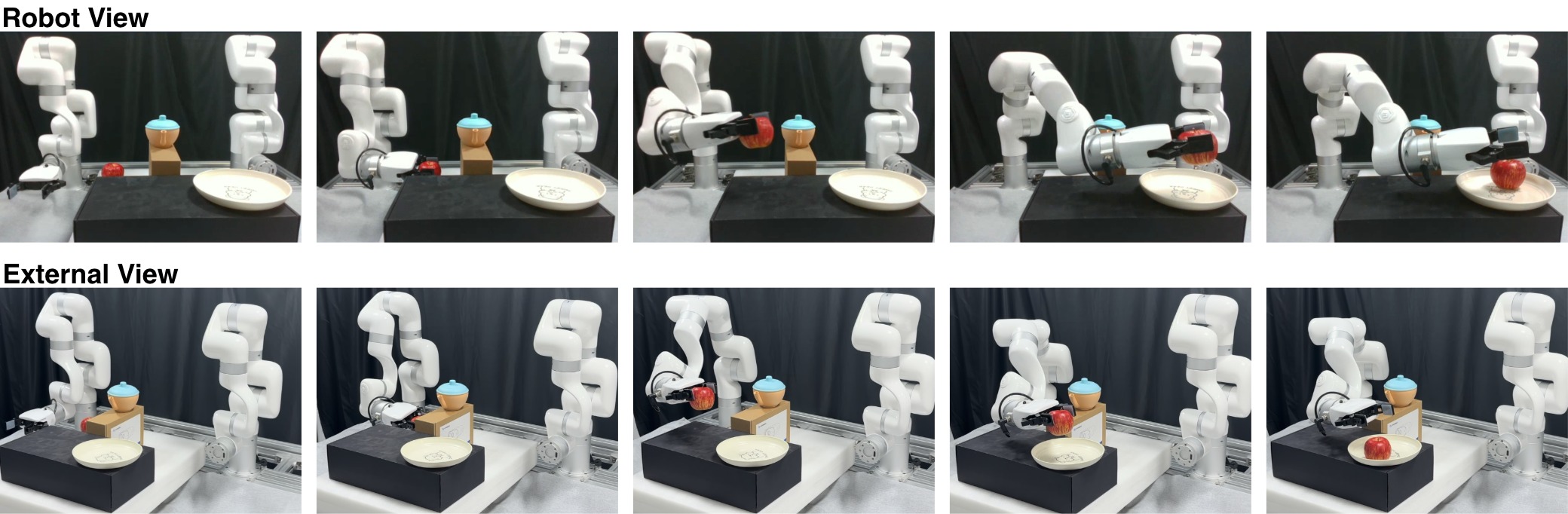}
    \caption{Qualitative real-world pick-and-place sequence. The top row shows the robot-view camera, and the bottom row shows an external camera view of the same execution.}
    \label{fig:real_robot_qualitative}
\end{figure*}

\subsection{Training Configuration}
We initialize our model from a KineBridge-WAM checkpoint trained on LIBERO and fine-tune it on the real-world apple manipulation data in two consecutive 2,000-step stages, for 4,000 additional optimizer updates. Both stages use batch size one, bf16 precision, and AdamW. The first stage uses a base learning rate of $1\times10^{-5}$, cosine scheduling, and 100-step linear warmup. The second stage loads the first-stage 2,000-step weights but reinitializes the optimizer and scheduler, using a constant $1\times10^{-5}$ learning rate, zero warmup, $0.01$ weight decay, maximum gradient norm 1.0, and seed 42. Both stages follow the training strategy of the LIBERO setup, including the same choice of trainable and frozen modules. 

\begin{figure}[!t]
    \centering
    \includegraphics[width=\columnwidth]{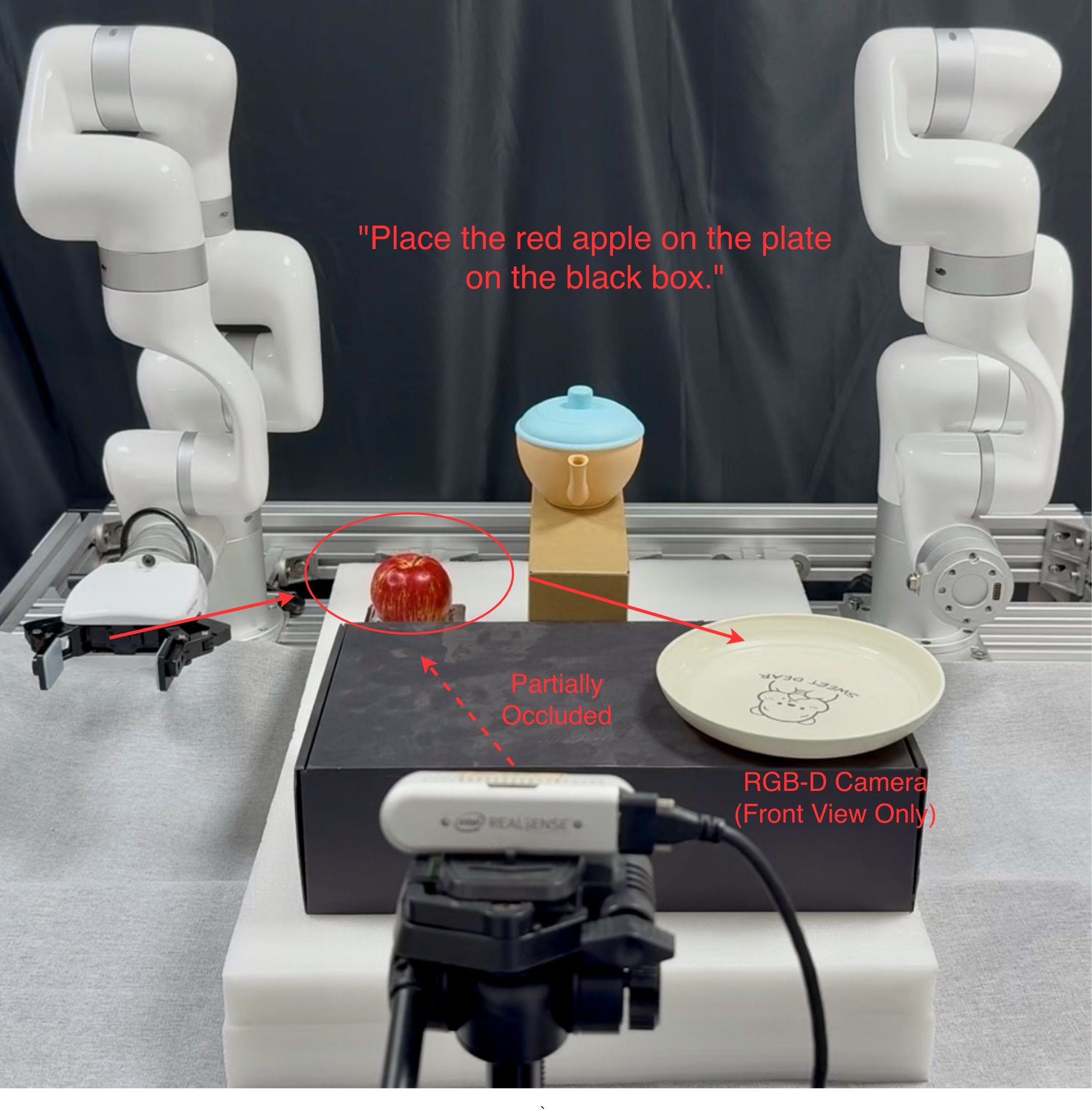}
    \caption{Real-world manipulation setup. The policy receives only the front-view RGB-D observation, in which the apple is partially occluded by the black box. The task is to place the red apple on the plate on the black box.}
    \label{fig:real_robot_setup}
\end{figure}

\subsection{Inference and Execution Configuration}
At execution time, the model uses a 33-frame prediction window conditioned on the current RGB-D frame to predict a horizon of 32 actions. Inference at rollout runs on one NVIDIA RTX 4090 GPU. We use 10 diffusion denoising steps with seed 42, enqueue only the first 10 predicted actions, and replan after each action block. Each action has a nominal duration of 0.05~s, yielding a 20~Hz policy waypoint rate. The Cartesian servo controller runs at 100~Hz with a 10-action prefilled queue. Predicted normalized translation and rotation increments are scaled by 0.05~m and 0.5~rad, respectively. Before execution, the arm moves to the recorded initial TCP pose at 60~mm/s and 500~mm/s$^2$. During execution, Cartesian servo commands are rate-limited to 120~mm/s and 1,200~mm/s$^2$ in translation, and 1.5~rad/s and 12~rad/s$^2$ in rotation. The gripper is commanded at 225~mm/s. 

\subsection{Results}
On the real-world apple pick-and-place task, KineBridge-WAM achieves a task
success rate of \textbf{60\%} (12 successful rollouts out of 20 trials).
Figure~\ref{fig:real_robot_qualitative}
visualizes a representative successful rollout: the top row presents the
policy's \emph{Robot View}, while the bottom row provides the corresponding
\emph{External View}. The sequence shows the robot grasping the partially
occluded apple, transporting it around the black-box obstacle, and placing it
on the plate.

\section{Shared Space for Scene--Action Bridging}
\label{sec:fk_frames}

Camera calibration and forward kinematics (FK) provide a common metric 3D reference for scene geometry and gripper motion.

For a fixed calibrated camera, depth is reconstructed in the robot-world frame as
\begin{equation}
    P^w_t(\mathbf{u})
    = \mathcal{T}^w_c\!\left(
      \phi^{-1}\bigl(\mathbf{u},D_t(\mathbf{u})\bigr)
      \right),
    \label{eq:depth_to_world}
\end{equation}
where $\phi^{-1}$ back-projects a pixel using the camera intrinsics, and $\mathcal{T}^w_c$ maps camera-frame points to the world frame. Here, $D_t$ denotes metric optical-axis depth before normalization and clipping.

FK likewise provides world-frame gripper-surface points $X^w_{t,n}$. K3DV expresses their consecutive displacements in the instantaneous EE frame (Eq.~\eqref{eq:ee_surface_velocity}). Rotating these displacements back to the world frame gives
\begin{equation}
    X^w_{t+1,n}-X^w_{t,n}
    = R^w_{\mathrm{ee},t}\,\mathcal{V}^{\mathrm{ee}}_{t,n},
    \label{eq:k3dv_to_world}
\end{equation}
where $R^w_{\mathrm{ee},t}$ is the EE-to-world rotation, which preserves displacement norms and metric scale.

Thus, scene points and gripper displacements are anchored to the same world frame and metric scale. These geometric mappings are determined by calibration and kinematics, while KBQs learn associations between scene features and kinematic motion through $\mathcal{L}_{\mathrm{kin}}$.

\section{Additional Ablations}
\subsection{Stage 1 Training Strategy}
All LIBERO-Occ experiments are initialized from the FastWAM checkpoint trained on the original LIBERO benchmark. We then perform depth-aware fine-tuning on LIBERO and evaluate the resulting policy directly on LIBERO-Occ without additional adaptation. All configurations use the agent-view-only setting, i.e., without wrist images. Table~\ref{tab:trainable_modules} examines which pretrained modules should be unfrozen when introducing depth maps in Stage~1. This experiment is conducted before adding Kinematic Bridge Queries (KBQs) and the Kinematic 3D Velocity Field (K3DV).

Starting from all QKV, additionally unfreezing the Action Expert Feed Forward Network (FFN) and self-attention output projection raises the average success rate from 63.30\% to 64.00\%. Adding the modulation layers maintains this average while achieving the best Spatial score of 77.00\%, whereas further unfreezing the encoder and output heads reduces the average to 63.50\%. These results favor targeted adaptation of the Action Expert over broader parameter updates. We therefore adopt the cumulative configuration through modulation in Stage~1 while keeping the encoders and remaining heads frozen.

\subsection{Kinematic Bridge Query Length}
As shown in Table~\ref{tab:learnable_token_length}, we examine the capacity required to bridge scene geometry and robot actions. Performance remains relatively stable across token lengths, indicating that the proposed bridge is not highly sensitive to this hyperparameter. Nevertheless, 128 KBQs give the highest average, 64.50\%, and the strongest Object (87.40\%) and LIBERO-10 (33.60\%) results. Fewer queries may restrict the capacity to aggregate diverse spatial-dynamics cues, whereas increasing the length to 256 introduces redundant tokens without improving correspondence learning. We therefore adopt 128 KBQs in all experiments to balance representation capacity and computational efficiency.

\begin{table}[!t]
\centering
\normalsize
\setlength{\tabcolsep}{1pt}
\captionof{table}{Cumulative ablation of Stage-1 trainable modules for depth adaptation on LIBERO-Occ without wrist images, conducted before adding KBQs and K3DV. ``all QKV'' unfreezes the depth patch embedding, the visual--depth and action QKV projections, and the depth head. Each ``+'' row additionally unfreezes the named modules on top of all preceding rows.}
\label{tab:trainable_modules}
\begin{tabular*}{\columnwidth}{@{\extracolsep{\fill}}>{\raggedright\arraybackslash}p{0.34\columnwidth}|ccccc@{}}
\toprule
\shortstack[l]{Trainable \\ Modules} & Spatial & Goal & Object & \shortstack{LIBERO-\\10} & Avg. \\
\midrule
all QKV                 & 74.60 & 59.20 & \textbf{86.80} & \textbf{32.60} & 63.30 \\
\shortstack[l]{$\quad$+ Action FFN +\\$\qquad$self-o} & 75.80 & 62.20 & 86.00 & 32.00 & \textbf{64.00} \\
$\quad$+ modulation     & \textbf{77.00} & 62.20 & 86.40 & 30.40 & \textbf{64.00} \\
$\quad$+ encoder + head & 73.80 & \textbf{62.60} & 85.60 & 32.00 & 63.50 \\
\bottomrule
\end{tabular*}
\end{table}

\begin{table}[!t]
\centering
\large
\setlength{\tabcolsep}{1pt}
\caption{A moderate KBQ length balances spatial-dynamics capacity and efficiency, with 128 queries achieving the best overall performance on LIBERO-Occ.}
\label{tab:learnable_token_length}
\begin{tabular*}{\columnwidth}{@{\extracolsep{\fill}}l|ccccc@{}}
\toprule
KBQ Length & Spatial & Goal & Object & \shortstack{LIBERO-\\10} & Avg. \\
\midrule
16  & 74.40 & 62.80 & 86.00 & 33.00 & 64.05 \\
32  & 76.00 & 62.60 & 87.00 & 32.00 & 64.40 \\
64  & 75.80 & 61.60 & 86.40 & 32.00 & 63.95 \\
\textbf{128} & \textbf{75.80} & \textbf{61.20} & \textbf{87.40} & \textbf{33.60} & \textbf{64.50} \\
256 & 75.00 & 60.80 & 86.00 & 33.20 & 63.75 \\
\bottomrule
\end{tabular*}
\end{table}

\subsection{K3DV Training Strategy}
Table~\ref{tab:k3dv_training_strategy} isolates two design choices for K3DV: whether kinematic supervision should be introduced jointly with the Stage-1 objectives or deferred to Stage~2, and which parameters should be optimized in Stage~2. In the two-stage setting, Stage~1 learns the SGTs and KBQs with $\mathcal{L}_v+\mathcal{L}_d+\mathcal{L}_a$. The one-stage alternative instead optimizes $\mathcal{L}_v+\mathcal{L}_d+\mathcal{L}_a+\mathcal{L}_{\mathrm{kin}}$ jointly. After Stage~1, the two-stage variants optimize $\mathcal{L}_{\mathrm{kin}}$ while varying the set of trainable modules.

\begin{table}[!t]
\centering
\normalsize
\setlength{\tabcolsep}{1pt}
\captionof{table}{K3DV supervision schedule and Stage-2 trainable modules on LIBERO-Occ without wrist images, with $d_k=64$. One-stage jointly optimizes $\mathcal{L}_{\mathrm{kin}}$ with the Stage-1 objectives; two-stage training first optimizes $\mathcal{L}_v+\mathcal{L}_d+\mathcal{L}_a$ and then applies $\mathcal{L}_{\mathrm{kin}}$. $H_{\mathrm{kin}}$ denotes the kinematic head. In the two-stage block, each ``+'' row cumulatively unfreezes the named module in addition to all modules above it.}
\label{tab:k3dv_training_strategy}
\begin{tabular*}{\columnwidth}{@{\extracolsep{\fill}}>{\raggedright\arraybackslash}p{0.34\columnwidth}|ccccc@{}}
\toprule
\shortstack[l]{Training Strategy /\\Trainable Modules} & Spatial & Goal & Object & \shortstack{LIBERO-\\10} & Avg. \\
\midrule
one-stage                  & 75.80 & 60.80 & 85.40 & 32.40 & 63.60 \\
two-stage: $H_{\mathrm{kin}}$ & 75.40 & 62.40 & \textbf{87.40} & 32.60 & 64.45 \\
$\quad$+ KBQs              & \textbf{76.60} & \textbf{63.00} & 87.00 & \textbf{33.20} & \textbf{64.95} \\
$\quad$+ Action Expert     & 75.40 & 60.80 & 86.00 & 32.00 & 63.55 \\
$\quad$+ action head       & 74.40 & 58.20 & 85.60 & 30.00 & 62.05 \\
$\quad$+ action encoder    & 76.40 & 59.80 & 84.80 & 29.40 & 62.60 \\
\bottomrule
\end{tabular*}
\end{table}

\begin{figure*}[!t]
\centering
\includegraphics[width=\textwidth]{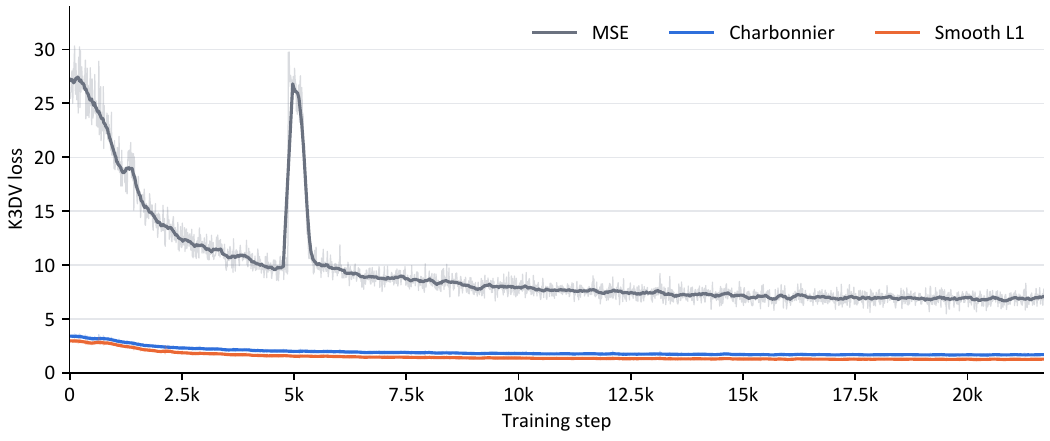}
\caption{Training curves of the Stage-2 K3DV loss under different loss functions. Smooth L1 and Charbonnier converge smoothly, whereas MSE exhibits a pronounced transient spike. Light lines show the raw training loss and dark lines its running mean.}
\label{fig:k3dv_loss_curves}
\end{figure*}

Introducing K3DV after Stage~1 is consistently preferable to joint optimization. Training only $H_{\mathrm{kin}}$ in Stage~2 already improves the average from 63.60\% to 64.45\%, and additionally updating the KBQs yields the best result under the fixed $d_k=64$ configuration, 64.95\% (+1.35 points over one-stage training). In contrast, cumulatively unfreezing the Action Expert, action head, or action encoder reduces performance, with the average falling to 62.05\% when the action head is also updated. These results suggest that the Stage-1 representations should remain stable while K3DV aligns the KBQs with kinematic motion. We therefore introduce K3DV in Stage~2 and optimize only the KBQs and $H_{\mathrm{kin}}$.

\subsection{K3DV Target Dimension}
The K3DV loss supervises the kinematic head $H_{\mathrm{kin}}$ with a PCA-projected velocity target $Y^{\mathrm{kin}}\in\mathbb{R}^{d_k}$, where $d_k$ is the dimensionality of the per-frame velocity representation predicted by the head. Before PCA, the target concatenates 3D velocities from 500 sampled gripper-surface points, yielding a 3x500-dimensional motion vector. We therefore sweep $d_k$ from 16 to 1,024: 16 provides a strongly compressed, capacity-limited setting, whereas 1,024 is a practical upper bound that remains below the raw target dimension. Table~\ref{tab:k3dv_target_dimension} examines how this dimension affects the scene--action bridge.

\begin{table}[!t]
\centering
\normalsize
\setlength{\tabcolsep}{1pt}
\captionof{table}{Effect of the kinematic head output dimension $d_k$ on LIBERO-Occ without wrist images. The per-frame velocity representation is supervised by PCA-projected K3DV targets through $\mathcal{L}_{\mathrm{kin}}$ in Stage~2.}
\label{tab:k3dv_target_dimension}
\begin{tabular*}{\columnwidth}{@{\extracolsep{\fill}}l|ccccc@{}}
\toprule
$d_k$ & Spatial & Goal & Object & \shortstack{LIBERO-\\10} & Avg. \\
\midrule
16   & 75.60 & 61.40 & 88.00 & 32.80 & 64.45 \\
32   & 74.80 & 60.80 & \textbf{88.20} & 33.60 & 64.35 \\
64   & 76.60 & 63.00 & 87.00 & 33.20 & 64.95 \\
128  & 75.20 & 62.40 & 86.80 & 33.80 & 64.55 \\
\textbf{256} & \textbf{78.80} & 63.00 & 87.00 & \textbf{34.40} & \textbf{65.80} \\
512  & 77.20 & \textbf{64.80} & 86.00 & 31.40 & 64.85 \\
1024 & 77.00 & 62.80 & 85.80 & 31.40 & 64.25 \\
\bottomrule
\end{tabular*}
\end{table}

The target dimension has a clear intermediate optimum. Increasing $d_k$ from 16 to 256 raises the average success rate from 64.45\% to 65.80\%, with the best Spatial (78.80\%) and LIBERO-10 (34.40\%) scores. The 16-dimensional target compresses the 1,500-dimensional motion signal most aggressively and correspondingly provides limited supervisory capacity. Although 512 achieves the strongest Goal score, its lower Object and LIBERO-10 performance reduces the average to 64.85\%. Expanding the target further to 1024 decreases the average to 64.25\%, while smaller targets of 16--128 remain below the 256-dimensional setting. We therefore set $d_k=256$, which provides the most effective K3DV supervision overall.

\begin{table}[!t]
\centering
\normalsize
\setlength{\tabcolsep}{1pt}
\captionof{table}{Effect of the Stage-2 K3DV loss function on LIBERO-Occ without wrist images. All settings use the same K3DV target and kinematic head configuration.}
\label{tab:k3dv_loss_type}
\begin{tabular*}{\columnwidth}{@{\extracolsep{\fill}}l|ccccc@{}}
\toprule
Loss & Spatial & Goal & Object & \shortstack{LIBERO-\\10} & Avg. \\
\midrule
\textbf{Smooth L1} & \textbf{78.80} & \textbf{63.00} & \textbf{87.00} & \textbf{34.40} & \textbf{65.80} \\
MSE                & 73.60 & \textbf{63.00} & \textbf{87.00} & 33.80 & 64.35 \\
Charbonnier        & 77.00 & 61.60 & 84.80 & 29.40 & 63.20 \\
\bottomrule
\end{tabular*}
\end{table}

\subsection{K3DV Loss Function}
We next examine the loss used to supervise the PCA-projected K3DV target in Stage~2. Figure~\ref{fig:k3dv_loss_curves} visualizes the optimization behavior, and Table~\ref{tab:k3dv_loss_type} compares Smooth L1 with mean squared error (MSE) and the Charbonnier loss under the same training configuration.
Figure~\ref{fig:k3dv_loss_curves} complements the task-level comparison by revealing distinct optimization behavior. MSE exhibits a pronounced transient spike at approximately 5k training steps, whereas Smooth L1 decays smoothly throughout training. Charbonnier is similarly stable but does not translate this behavior into the strongest downstream performance. Smooth L1 achieves the best average success rate, 65.80\%, exceeding MSE and Charbonnier by 1.45 and 2.60 points, respectively. The gain over MSE is driven primarily by Spatial (+5.20 points) and LIBERO-10 (+0.60 points), while Goal and Object remain unchanged. Charbonnier further lowers the average, particularly on Object and LIBERO-10. These results favor Smooth L1 for K3DV supervision, as its reduced sensitivity to large residuals can better accommodate variation in the kinematic target. We therefore use Smooth L1 for $\mathcal{L}_{\mathrm{kin}}$.

\subsection{K3DV Coordinate Frame}
We compare K3DV targets represented in the end-effector (EE) frame with those represented in the robot-world frame. As discussed in Sec.~\ref{sec:kinematic_bridge}, expressing gripper-surface motion in the instantaneous EE frame removes dependence on a fixed global placement. Table~\ref{tab:k3dv_coordinate_frame} evaluates the impact of this coordinate choice.

\begin{table}[!t]
\centering
\normalsize
\setlength{\tabcolsep}{1pt}
\captionof{table}{Effect of the K3DV coordinate frame on LIBERO-Occ without wrist images. ``EE'' denotes the instantaneous end-effector frame, and ``robot-world'' denotes the global robot-world frame.}
\label{tab:k3dv_coordinate_frame}
\begin{tabular*}{\columnwidth}{@{\extracolsep{\fill}}l|ccccc@{}}
\toprule
Coordinate Frame & Spatial & Goal & Object & \shortstack{LIBERO-\\10} & Avg. \\
\midrule
\textbf{EE (end-effector)} & \textbf{78.80} & \textbf{63.00} & \textbf{87.00} & \textbf{34.40} & \textbf{65.80} \\
robot-world                & 74.60 & 62.80 & 85.60 & 33.80 & 64.20 \\
\bottomrule
\end{tabular*}
\end{table}

\begin{table}[!t]
\centering
\normalsize
\setlength{\tabcolsep}{1pt}
\captionof{table}{Effect of the robot-surface region used to sample 3D points for K3DV on LIBERO-Occ without wrist images, with $d_k=256$. ``Gripper only'' samples points exclusively from the gripper surface; ``whole body'' samples from the complete robot body.}
\label{tab:k3dv_sampling_region}
\begin{tabular*}{\columnwidth}{@{\extracolsep{\fill}}l|ccccc@{}}
\toprule
Sampling Region & Spatial & Goal & Object & \shortstack{LIBERO-\\10} & Avg. \\
\midrule
\textbf{Gripper only} & \textbf{78.80} & \textbf{65.00} & \textbf{87.20} & \textbf{34.60} & \textbf{66.40} \\
Whole body            & \textbf{78.80} & 63.00 & 87.00 & 34.40 & 65.80 \\
\bottomrule
\end{tabular*}
\end{table}

Representing K3DV in the EE frame improves the average success rate by 1.60 points over the robot-world frame (65.80\% vs. 64.20\%). The improvement is most pronounced on Spatial (+4.20 points), while Goal, Object, and LIBERO-10 improve by 0.20, 1.40, and 0.60 points, respectively. These results show that an end-effector-centric representation provides a more transferable kinematic target for linking gripper motion with scene geometry. We therefore use the EE frame for K3DV.

\subsection{K3DV Point-Sampling Region}
K3DV is constructed from 3D velocities of sampled robot-surface points. Table~\ref{tab:k3dv_sampling_region} compares sampling only from the gripper surface with sampling across the whole robot body.

Under the fixed $d_k=256$ configuration, sampling only from the gripper surface yields a 0.60-point gain in average success rate over whole-body sampling (66.40\% vs. 65.80\%). It matches whole-body sampling on Spatial and improves Goal, Object, and LIBERO-10 by 2.00, 0.20, and 0.20 points, respectively. Since the gripper directly mediates object interaction, concentrating K3DV supervision on its motion provides a more action-relevant signal; including additional robot-body points can dilute this signal with less informative motion. We therefore sample K3DV points exclusively from the gripper surface.

\subsection{Depth Modality and Source}
All main-paper results use models trained on VGGT-Omega~\cite{wang2026vggtomega} depth estimated from complete video sequences and evaluated with environment depth. We avoid VGGT-Omega depth at inference because a rollout exposes only the current frame, and single-frame estimates are not scale-consistent across replanning steps, unlike the temporally consistent whole-video estimates used for training. Table~\ref{tab:depth_modality_source} examines whether our gains depend on the inference-time depth modality or source. Without depth input, jointly denoising the first-frame depth with the video achieves 66.00\%, close to the default 66.40\%; replacing environment depth with single-frame VGGT-Omega estimates yields 65.55\%.

\begin{table}[!t]
\centering
\normalsize
\setlength{\tabcolsep}{1pt}
\caption{Effect of the inference-time depth modality and depth source on LIBERO-Occ without wrist images. ``Env.'' and ``VGGT'' denote RGB-D input with environment depth and single-frame VGGT-Omega depth, respectively; ``RGB only'' receives no depth observation.}
\label{tab:depth_modality_source}
\begin{tabular*}{\columnwidth}{@{\extracolsep{\fill}}l|ccccc@{}}
\toprule
Input & Spatial & Goal & Object & \shortstack{LIBERO-\\10} & Avg. \\
\midrule
\textbf{Env.} & \textbf{78.80} & \textbf{65.00} & \textbf{87.20} & 34.60 & \textbf{66.40} \\
RGB only      & 78.00 & 64.20 & 87.00 & \textbf{34.80} & 66.00 \\
VGGT          & 77.40 & 63.80 & 86.80 & 34.20 & 65.55 \\
\bottomrule
\end{tabular*}
\end{table}

\subsection{Inference Efficiency}
Table~\ref{tab:inference_efficiency} reports latency per 32-action chunk (10 denoising steps, one A800 GPU) and LIBERO-Occ success without wrist images. With 128 KBQs, KineBridge-WAM improves success over FastWAM by 4.20 points with only 2.6~ms (0.5\%) additional latency and remains faster than X-WAM. Increasing KBQs to 512 and 1,024 raises latency to 509.4~ms and 527.6~ms, respectively, while reducing success. A compact set of KBQs thus delivers the gain at negligible inference cost.

\begin{table}[!t]
\centering
\normalsize
\setlength{\tabcolsep}{1pt}
\caption{Inference latency per 32-action chunk (10 denoising steps, one A800 GPU) and average success rate (\%) on LIBERO-Occ without wrist images.}
\label{tab:inference_efficiency}
\begin{tabular*}{\columnwidth}{@{\extracolsep{\fill}}l|cc@{}}
\toprule
Method & ms/chunk & Avg. \\
\midrule
FastWAM                  & 501.5 & 62.20 \\
X-WAM                    & 511.1 & 41.70 \\
\textbf{Ours (128 KBQs)} & \textbf{504.1} & \textbf{66.40} \\
Ours (512 KBQs)          & 509.4 & 65.30 \\
Ours (1,024 KBQs)        & 527.6 & 64.85 \\
\bottomrule
\end{tabular*}
\end{table}

\section{Analysis of the Scene--Action Bridge}

\subsection{Learned Geometry--Action Correspondence}
\label{sec:geometry_action_correspondence}
K3DV and depth are expressed in the same metric space by construction: K3DV is the world-frame displacement of gripper-surface points rotated into the EE frame, which preserves norms, and depth back-projects through the camera parameters into the same world frame. To quantify the correspondence that the KBQs learn between the two, we start from the Stage-1 checkpoint, train only the KBQs, and measure the cosine similarity between the K3DV predicted from the KBQs and scene-derived 3D gripper displacements. The latter are obtained by tracking frame-0 gripper points through the predicted video and back-projecting them with the predicted depth. As shown in Table~\ref{tab:geometry_action_correspondence}, the similarity rises monotonically during training, from 0.070 to 0.23 after 10,000 steps, indicating that the K3DV-supervised KBQs become increasingly consistent with gripper motion recovered from the predicted scene geometry.

\begin{table}[!t]
\centering
\normalsize
\setlength{\tabcolsep}{1pt}
\caption{Cosine similarity between KBQ-predicted K3DV and scene-derived 3D gripper displacements during Stage-2 training.}
\label{tab:geometry_action_correspondence}
\begin{tabular*}{\columnwidth}{@{\extracolsep{\fill}}l|cccccc@{}}
\toprule
Step & 0 & 2k & 4k & 6k & 8k & 10k \\
\midrule
Cosine sim. & 0.070 & 0.142 & 0.169 & 0.191 & 0.229 & 0.23 \\
\bottomrule
\end{tabular*}
\end{table}

\section{Additional Results}

\begin{figure*}[!t]
    \centering
    \includegraphics[width=\textwidth]{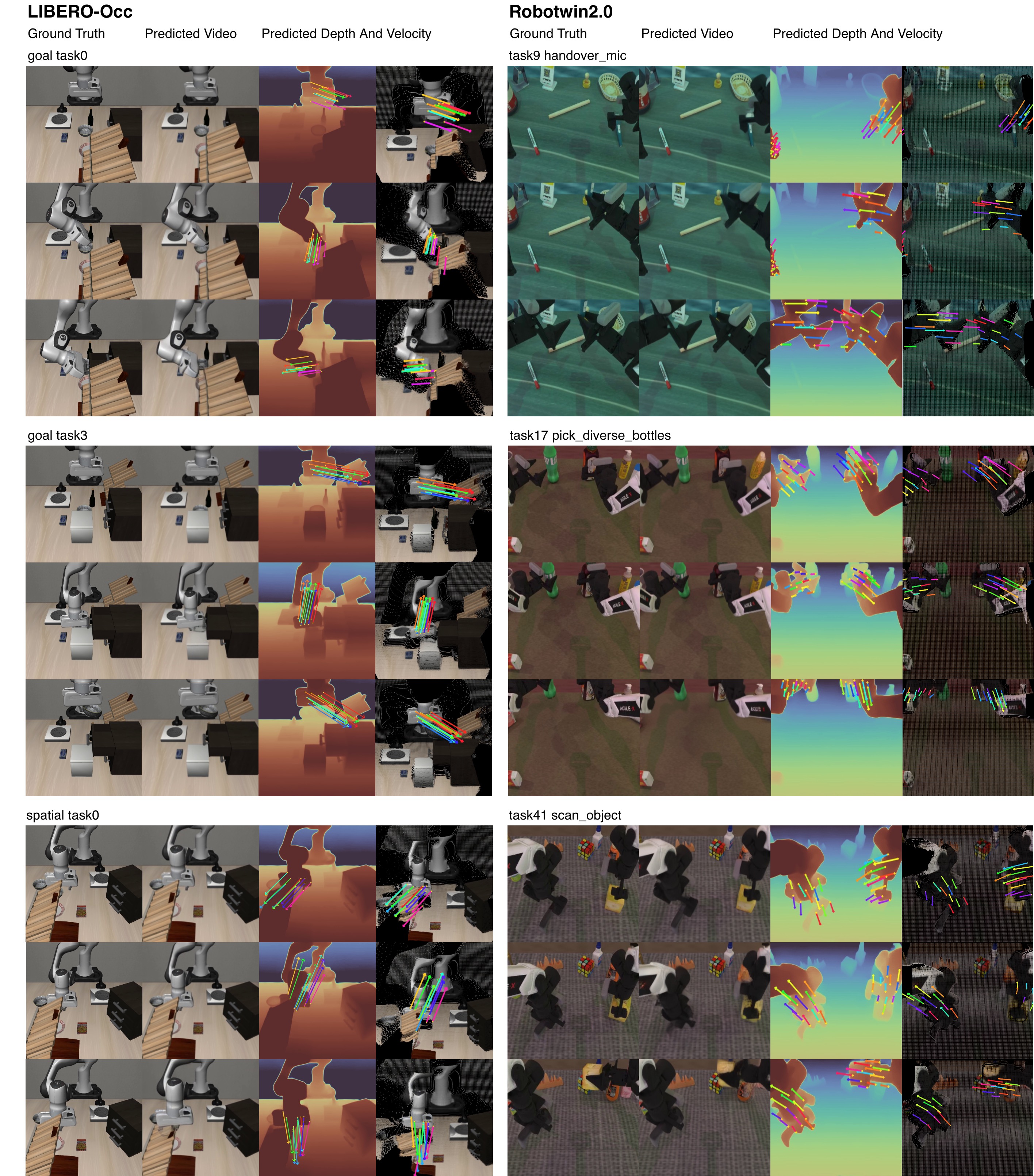}
    \caption{Additional qualitative results on LIBERO-Occ and RoboTwin~2.0.
    Ground Truth and Predicted
    Video compare scene evolution, while Predicted Depth and Velocity visualize
    the recovered depth structure and K3DV gripper-surface motion. Colored
    arrows denote the predicted gripper-surface velocity vectors.}
    \label{fig:appendix_qualitative_results}
\end{figure*}

Figure~\ref{fig:appendix_qualitative_results} presents additional qualitative results on LIBERO-Occ and RoboTwin~2.0. The Ground Truth and Predicted Video columns show the observed and generated scene evolution, and the Predicted Depth and Velocity columns visualize the predicted depth and K3DV gripper-surface motion. The learned bridge aligns the action velocity field with scene depth in a shared metric 3D space, keeping scene geometry and embodiment-specific motion spatially consistent. Across spatial, goal-directed, handover, and object-manipulation tasks, the predictions preserve the scene layout while tracking the changing gripper configuration and motion direction. Table~\ref{tab:robotwin_per_task_results} reports per-task RoboTwin~2.0 success rates; its Overall row gives the main-paper results.

\begin{table}[!t]
    \centering
    \fontsize{7.5}{8.4}\selectfont
    \setlength{\tabcolsep}{2pt}
    \caption{RoboTwin~2.0 success rates (\%) of each task in the Clean and Random settings, with 100 rollouts per task. The Overall row gives the
    main-paper results.}
    \label{tab:robotwin_per_task_results}
    \begin{tabular*}{\columnwidth}{@{\extracolsep{\fill}}lcc@{}}
        \toprule
        Task & Clean & Random \\
        \midrule
        adjust\_bottle & 100.0 & 100.0 \\
        beat\_block\_hammer & 100.0 & 99.0 \\
        blocks\_ranking\_rgb & 100.0 & 100.0 \\
        blocks\_ranking\_size & 100.0 & 100.0 \\
        click\_alarmclock & 100.0 & 100.0 \\
        click\_bell & 95.0 & 83.0 \\
        dump\_bin\_bigbin & 96.0 & 96.0 \\
        grab\_roller & 100.0 & 100.0 \\
        handover\_block & 100.0 & 89.0 \\
        handover\_mic & 100.0 & 100.0 \\
        lift\_pot & 100.0 & 100.0 \\
        move\_can\_pot & 94.0 & 91.0 \\
        move\_playingcard\_away & 100.0 & 100.0 \\
        move\_stapler\_pad & 84.0 & 57.0 \\
        hanging\_mug & 57.0 & 66.0 \\
        open\_laptop & 100.0 & 100.0 \\
        open\_microwave & 11.0 & 11.0 \\
        pick\_diverse\_bottles & 93.0 & 94.0 \\
        pick\_dual\_bottles & 100.0 & 100.0 \\
        place\_a2b\_left & 100.0 & 96.0 \\
        place\_a2b\_right & 100.0 & 98.0 \\
        place\_bread\_basket & 99.0 & 100.0 \\
        place\_bread\_skillet & 95.0 & 100.0 \\
        place\_can\_basket & 78.0 & 80.0 \\
        place\_cans\_plasticbox & 100.0 & 100.0 \\
        place\_container\_plate & 100.0 & 100.0 \\
        place\_dual\_shoes & 96.0 & 100.0 \\
        place\_empty\_cup & 100.0 & 100.0 \\
        place\_fan & 100.0 & 96.0 \\
        place\_burger\_fries & 100.0 & 100.0 \\
        place\_mouse\_pad & 85.0 & 90.0 \\
        place\_object\_basket & 94.0 & 88.0 \\
        place\_object\_scale & 96.0 & 92.0 \\
        place\_object\_stand & 100.0 & 91.0 \\
        place\_phone\_stand & 100.0 & 100.0 \\
        move\_pillbottle\_pad & 100.0 & 98.0 \\
        place\_shoe & 100.0 & 100.0 \\
        press\_stapler & 81.0 & 84.0 \\
        put\_bottles\_dustbin & 95.0 & 91.0 \\
        put\_object\_cabinet & 100.0 & 88.0 \\
        rotate\_qrcode & 97.0 & 92.0 \\
        scan\_object & 90.0 & 94.0 \\
        shake\_bottle & 100.0 & 100.0 \\
        shake\_bottle\_horizontally & 100.0 & 100.0 \\
        stack\_blocks\_three & 100.0 & 100.0 \\
        stack\_blocks\_two & 100.0 & 100.0 \\
        stack\_bowls\_three & 91.0 & 83.0 \\
        stack\_bowls\_two & 100.0 & 100.0 \\
        stamp\_seal & 74.0 & 87.0 \\
        turn\_switch & 58.0 & 80.0 \\
        \midrule
        \textbf{Overall} & \textbf{93.18} & \textbf{92.28} \\
        \bottomrule
    \end{tabular*}
\end{table}

\end{document}